\pdfoutput=1
\documentclass[lettersize,journal]{IEEEtran}
\usepackage{amsmath,amsfonts}
\usepackage{algorithmic}
\usepackage{algorithm}
\usepackage{array}
\usepackage[caption=false,font=normalsize,labelfont=sf,textfont=sf]{subfig}
\usepackage{textcomp}
\usepackage{stfloats}
\usepackage{url}
\usepackage{verbatim}
\usepackage{graphicx}
\usepackage{cite}
\usepackage{verbatim}
\usepackage{multirow}
\usepackage[table]{xcolor}
\usepackage{booktabs}   
\usepackage{adjustbox}  
\usepackage{pifont}
\usepackage{amssymb}
\newcommand{\cmark}{\checkmark}
\usepackage{csquotes}
\usepackage[normalem]{ulem}
\usepackage{makecell}
\usepackage{url}
\usepackage{hyperref}

\begin{document}

\title{Align What Matters: Selective Source-Oriented \\Audio–Visual Alignment for Sound Source Localization}

\author{
Wongyu Lee,
YoungBin Kim,
KunHo Heo,
MyeongAh Cho$^{\dag}$%
\thanks{Wongyu Lee and YoungBin Kim are with the Department of Artificial Intelligence, Kyung Hee University, Yongin-si 17104, Republic of Korea, and KunHo Heo and MyeongAh Cho are with the Department of Software Convergence, Kyung Hee University, Yongin-si 17104, Republic of Korea (e-mail: fovert@khu.ac.kr; youngbean@khu.ac.kr; hkh7710@khu.ac.kr; \mbox{maycho@khu.ac.kr}).}%
\thanks{$^{\dag}$Corresponding author.}%
\thanks{The supplementary material for this paper is available at \mbox{https://ieeexplore.ieee.org/document/11783166}.}%
\thanks{\copyright~2026 IEEE. Personal use of this material is permitted. Permission from IEEE must be obtained for all other uses, in any current or future media, including reprinting/republishing this material for advertising or promotional purposes, creating new collective works, for resale or redistribution to servers or lists, or reuse of any copyrighted component of this work in other works. DOI: 10.1109/TMM.2026.3751969}%
}

\markboth{IEEE Transactions on Multimedia} 
{Lee \MakeLowercase{\textit{et al.}}: Align What Matters}


\maketitle

\begin{abstract}
Sound Source Localization (SSL) aims to identify sound-emitting regions in an image given an audio–image pair. Most existing approaches encode the entire audio signal into a single global representation and align it with local visual features via contrastive learning. However, real-world audio signals contain semantically heterogeneous components, such as background noise and ambient sounds, which are often not visually grounded in the scene and are indiscriminately treated as alignment signals in conventional frameworks. This results in alignment ambiguity, leading to unstable audio–visual correspondence and degraded localization performance.
To address this limitation, a two-component learning framework is introduced to selectively regulate the contribution of audio components to audio–visual alignment. Visual-Guided Selective Perception (VGSP) performs selective feature reweighting conditioned on visual cues, preserving scene-consistent audio candidates within the global audio representation while suppressing scene-irrelevant components. Building on these scene-level candidate representations, Coarse-to-Fine Semantic Alignment (CFSA) introduces a dedicated alignment objective that progressively enforces alignment consistency, encouraging audio components corresponding to the true sound source to form strong audio–visual correspondences. By explicitly controlling which audio components participate in alignment, the proposed framework enables stable and fine-grained audio–visual correspondence under heterogeneous acoustic conditions. Extensive experiments on six benchmarks—Flickr-SoundNet-Test, VGG-SS, Extended Flickr, Extended VGG-SS, AVSBench, and VPO—demonstrate strong and stable localization performance across diverse acoustic conditions, with consistent improvements over state-of-the-art methods in most settings. The project page is available at \url{https://visualsciencelab-khu.github.io/AWM_project}.
\end{abstract}


\section{Introduction}
\label{sec:intro}

\IEEEPARstart{M}{u}ltimodal understanding that jointly exploits audio and visual information is central to interpreting real-world scenes and supports a range of audio–visual tasks, including action recognition and event localization~\cite{han2024noise, assefa2023audio, sun2025listen}. Among these tasks, Sound Source Localization (SSL) focuses on estimating the spatial location of sound sources within a visual scene and plays a critical role in understanding interactions between sound-producing entities and their surrounding environments.

To achieve this, most existing SSL methods~\cite{ACL, SOUPLE, MO, LVS, FNAC, marginnce, alignment, JSA} adopt contrastive learning–based frameworks that encode the entire input audio into a single global representation and align it with spatial visual features corresponding to sound-source regions in the image. However, this formulation entails a structural limitation, as it assumes that the entire audio signal can be summarized into a single global representation and directly aligned with a visual sound source in the image. In real-world environments, audio signals instead consist of a mixture of heterogeneous components, many of which are unrelated to the target sound source. Many of these components are not visually grounded in the scene and therefore provide ambiguous or misleading alignment cues when compressed into a single global embedding.

\begin{figure}[!t]
    \centering
    \includegraphics[width=1.0\linewidth]{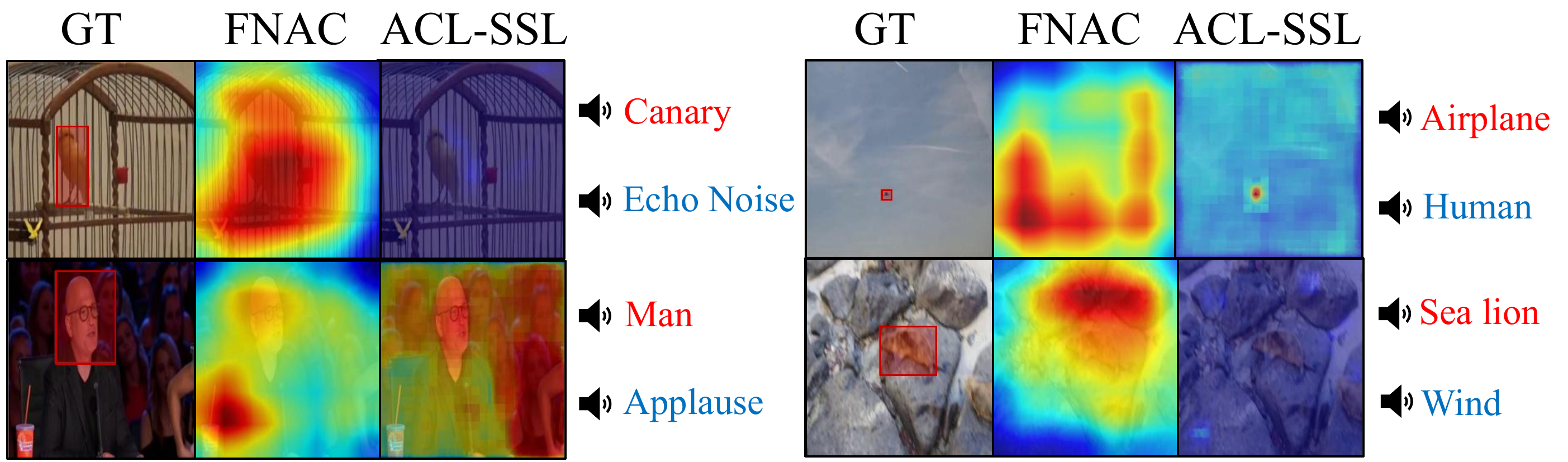}
    \caption{\textbf{Failure cases of prior SSL methods under heterogeneous acoustic conditions.}
    Qualitative comparison between ground-truth (GT) sound source locations and predictions produced by prior SSL methods~\cite{ACL,FNAC}. Red text indicates target sound sources, while blue text denotes background noise or acoustically irrelevant sounds.}
    \label{fig:fail}
    \vspace{-5mm}
\end{figure}

As a direct consequence of this formulation, the inclusion of source-irrelevant audio components distorts alignment signals, making it difficult to learn fine-grained audio–visual correspondences. Under real-world acoustic conditions where background noise, reverberation, or scene-irrelevant ambient sounds are present, this misalignment becomes more severe, causing audio–visual correspondences learned during training to become unstable and degrade at test time. Consequently, existing SSL methods~\cite{ACL, FNAC} frequently exhibit localization failures, such as co-localizing background regions together with the true sound source or, in some cases, failing to localize the sound source altogether, as qualitatively illustrated in Fig.~\ref{fig:fail}. Therefore, to achieve robust audio–visual alignment, a mechanism is required that ensures only audio components related to the true sound source participate in the alignment process.

\begin{figure*}[!t]
    \centering
    \includegraphics[width=\textwidth, height=5.2cm]{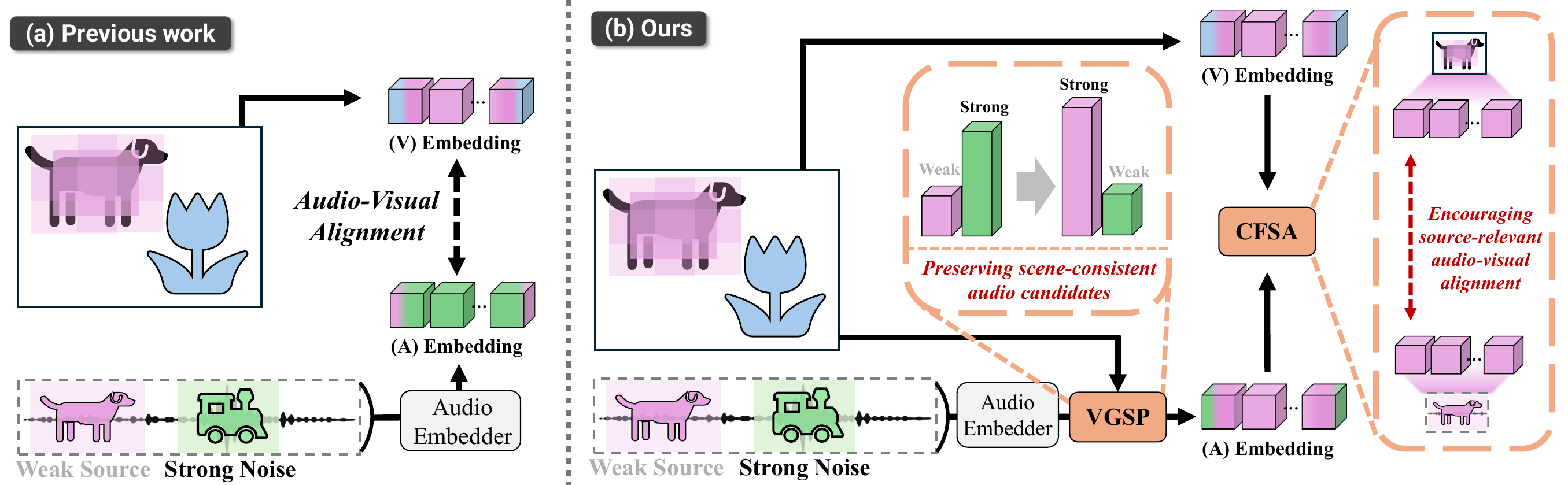}
    \vspace{-1em}
    \caption{\textbf{Comparison between previous SSL frameworks and the proposed approach.}
    Previous methods directly align global audio and visual embeddings, making them sensitive to acoustically irrelevant components. In contrast, the proposed method refines audio representations via VGSP and progressively improves audio–visual alignment through CFSA.}
    \label{fig:overview}
    \vspace{-5mm}
\end{figure*}

To address this limitation, an intuitive analogy to human selective listening in noisy cocktail-party environments motivates a design principle that encourages only audio components related to the sound source to effectively participate in audio–visual alignment. Humans first attend to sounds that are relevant to the scene to form a set of candidate sound sources~\cite{Cocktail_SCENE}, and subsequently focus their attention progressively on these candidate sources to stably perceive the target sound source~\cite{Cocktail_CTF}. By modeling this selective listening process, a design principle for selective and progressive audio–visual alignment is derived.

\begin{figure}[t]
    \centering
    \includegraphics[width=1.0\linewidth]{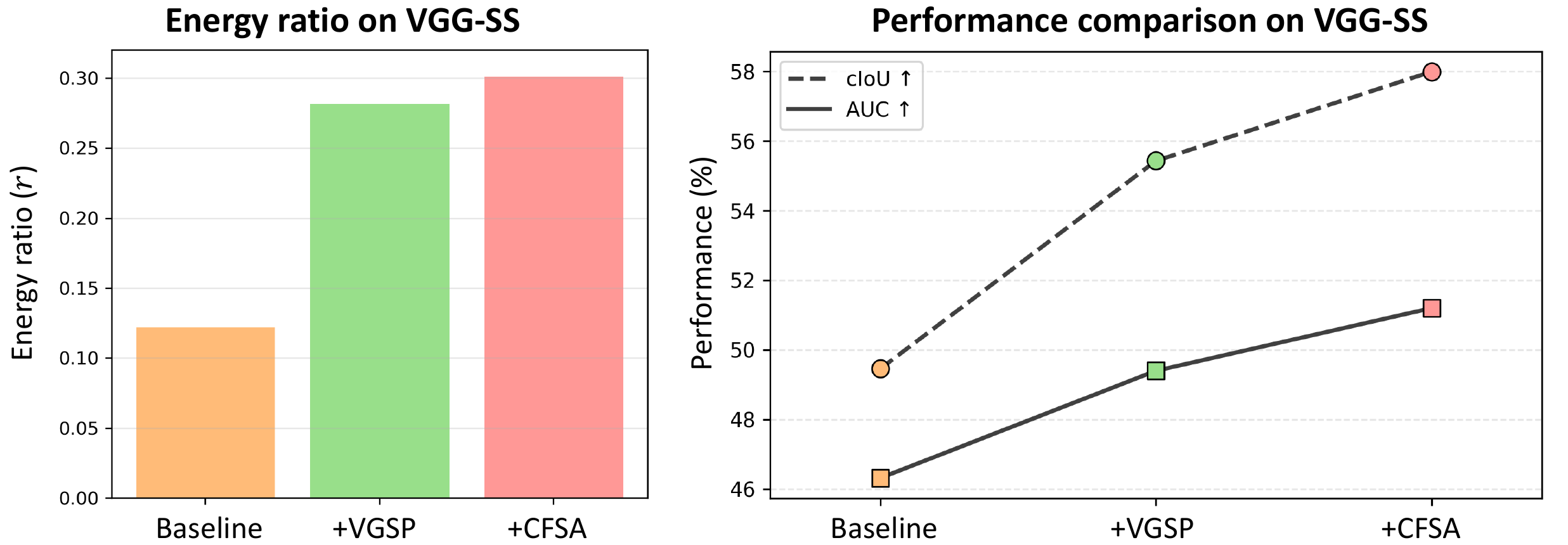}
    \caption{\textbf{Energy ratio of global audio representations $\mathbf{A}$ and localization performance on VGG-SS.} The baseline model exhibits a low energy ratio $r$ even after convergence, showing that a substantial portion of the global audio representation is not effectively aligned with the true sound-source region. When comparing different model variants, a higher proportion of sound-source-aligned components is associated with improved localization performance.
    }
    \label{fig:energy_ratio}
    \vspace{-7mm}
\end{figure}

Based on this selective listening process, two key components—\textbf{Visual-Guided Selective Perception (VGSP)} and \textbf{Coarse-to-Fine Semantic Alignment (CFSA)}—are introduced to prioritize the contribution of sound-source-related audio components during training. VGSP performs selective feature reweighting conditioned on visual cues, preserving scene-consistent audio candidates within the global audio representation while suppressing scene-irrelevant components. These scene-level candidate representations do not by themselves determine final localization relevance; rather, they form an intermediate candidate set that is more likely to contain components related to the true sound source. Building on these scene-level candidate representations, CFSA introduces a progressive alignment strategy inspired by annealing, in which the alignment criterion is gradually strengthened over the course of training, thereby encouraging only audio components that are semantically consistent with the true sound source to form increasingly strong alignment signals. The overall learning structure and its distinction from conventional SSL approaches are summarized in Fig.~\ref{fig:overview}.

By integrating these components, the framework selectively incorporates sound-source-related audio components into alignment, enabling stable audio–visual correspondence under heterogeneous acoustic conditions. Extensive experiments on six representative SSL benchmarks~\cite{flickr, LVS, flickr2, vggss, MO, AVSBench, VPO} demonstrate strong and stable sound source localization performance across diverse acoustic conditions, with consistent improvements over state-of-the-art methods in most settings.


\section{Observation}
\label{sec:obs}
This section examines how the internal composition of global audio representations relates to audio–visual alignment and sound source localization performance in a conventional SSL framework~\cite{ACL}. Existing methods summarize the entire audio signal into a single global representation, allowing all audio components to participate in alignment, despite their unequal contributions to alignment with the true sound source.

To examine this effect, the relationship between the proportion of sound-source-aligned audio components and localization performance is examined across different model variants, including a baseline SSL model~\cite{ACL} and its progressively refined variants. Sound-source-related components are operationally defined, for the purpose of analysis, as those that are effectively aligned with the ground-truth sound-source region, and this observation is intended as a diagnostic analysis without attributing the observed trends to specific architectural components.

Specifically, the global audio embedding $A$ is orthogonally projected onto the visual representation $v^{I}$ corresponding to the ground-truth sound-source region, yielding a sound-source-aligned component $A^{rel}$ and a residual component $A^{oth}$. The relative contribution of the aligned component is quantified by the energy ratio:

\begin{equation}
    r = \frac{||A^{rel}||_2}{||A^{rel}||_2 + ||A^{oth}||_2}.
\end{equation}

As shown in Fig.~\ref{fig:energy_ratio}, the baseline model exhibits a low energy ratio $r$ even after convergence on positive audio–image pairs~\cite{ACL}, indicating that a substantial portion of the global audio representation is not effectively aligned with the true sound source, which limits localization performance.

Across the evaluated model variants, a higher proportion of sound-source-aligned components is consistently associated with improved localization performance across both cIoU and AUC metrics. This trend suggests that stable and fine-grained audio–visual correspondence depends on whether the alignment signal is dominated by components that are aligned with—and thus visually grounded in—the true sound source. Overall, this observation indicates that conventional SSL frameworks mix aligned and non-aligned components within a single global audio representation, and motivates mechanisms that regulate which audio components participate in alignment so that source-consistent components primarily drive the correspondence.


\section{Related Works}
\label{sec:rel}
\subsection{Audio–Visual Alignment for Sound Source Localization}
Sound Source Localization (SSL) aims to identify the spatial location of a visual sound source in an image corresponding to a given audio signal. Owing to the high cost of constructing large-scale audio–visual datasets, most prior work relies on contrastive self-supervised learning with image–audio pairs. Early approaches~\cite{OTS} learn cross-modal semantic correspondence by aligning global audio and image representations, while subsequent methods~\cite{LVS} improve localization accuracy by introducing alignment between global audio embeddings and local visual features.

Building on the global-audio–local-image alignment paradigm, later studies propose learning strategies to improve alignment robustness~\cite{FNAC, alignment, marginnce, SSL_TIE}. Liu et al.~\cite{SSL_TIE} incorporate geometric consistency to maintain alignment under viewpoint and transformation changes. Park et al.~\cite{marginnce} introduce a negative margin to suppress noisy correspondences, while Senocak et al.~\cite{alignment} enhance alignment reliability via multi-view augmentation and nearest-neighbor positive pair construction. Sun et al.~\cite{FNAC} further mitigate false negatives to reduce erroneous negative sampling. ACL-SSL~\cite{ACL} extends this paradigm by projecting audio signals into the CLIP text embedding space and grounding them against local visual features via a pretrained segmentation model, achieving stronger audio-visual correspondence. Despite these advances, audio is still encoded as a single global embedding and aligned with visual representations without filtering source-irrelevant components, so background noise, reverberation, and other acoustically irrelevant signals inevitably participate in alignment, distorting the alignment signal and limiting the formation of robust audio–image correspondences.

To address this limitation, JSA~\cite{JSA} decomposes audio and visual representations into multiple slots via joint slot attention, where shared initial slots are iteratively updated by attending to features within each modality. The resulting slots are expected to capture distinct semantic components, and the target slot—shared across modalities—is expected to encode the common components corresponding to the sounding source and is then used to localize that source. However, although JSA encourages the target slot to capture the shared audio--visual components corresponding to the sounding source, its slot-based formulation does not explicitly enforce that the full range of source-related cues within each modality is preserved in the target slot representation.


In contrast to these approaches, the proposed method suppresses source-irrelevant components before alignment via VGSP and progressively focuses alignment toward the sounding source via CFSA, thereby explicitly ensuring that the full range of source-related components actively participates in alignment. Unlike ACL-SSL~\cite{ACL}, which uses the global audio embedding—containing source-irrelevant components such as background noise and reverberation—directly for alignment without any prior filtering, the proposed VGSP module selectively preserves scene-consistent audio components under visual guidance, ensuring that source-irrelevant signals are suppressed before alignment. Unlike JSA~\cite{JSA}, whose target slot is expected to capture the shared components corresponding to the sounding source but whose slot-based formulation does not explicitly enforce that the full range of source-related cues within each modality is preserved in the target slot representation, the proposed CFSA progressively focuses alignment toward the sounding source within the VGSP-refined representation, more explicitly encouraging the full range of source-related components to actively participate in alignment. This design enables the model to form more robust and precise audio–image correspondence, even in the presence of source-irrelevant acoustic components such as background noise and reverberation.

\begin{figure*}[!t]
    \centering
    \includegraphics[width=1.0\linewidth]{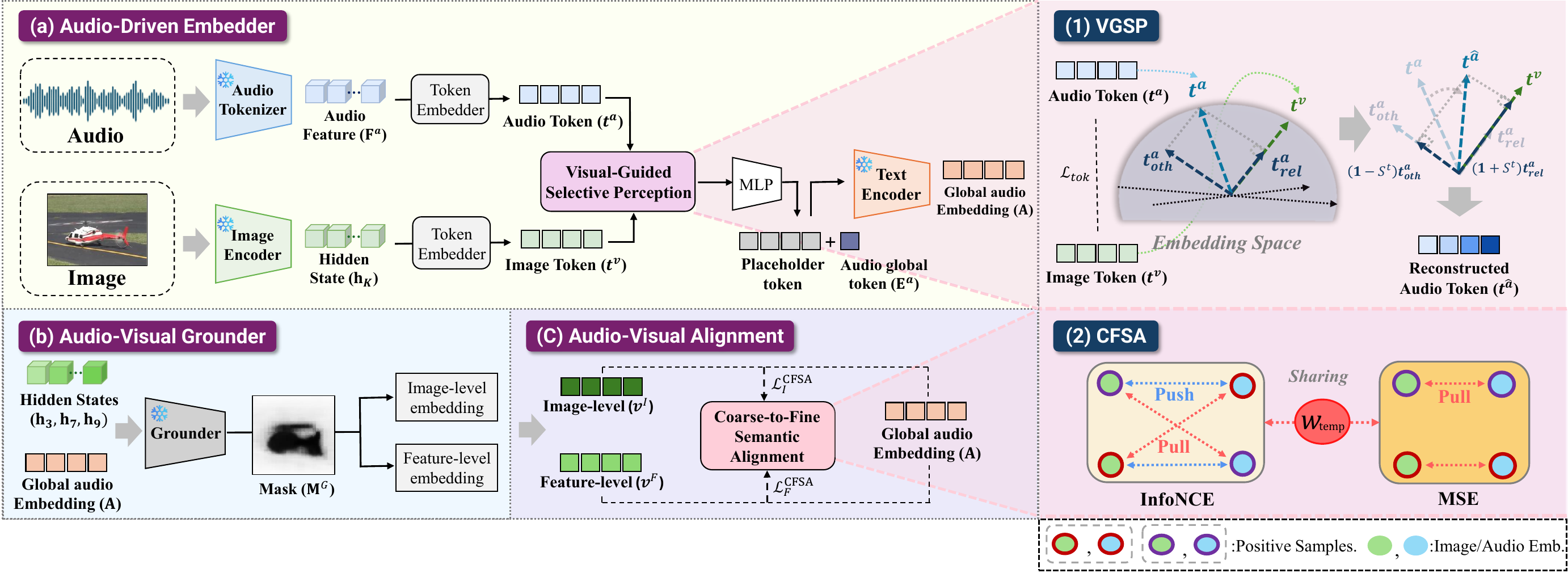}
    \caption{\textbf{Overview of the proposed framework.} Audio features $\mathbf{F}^a$ and the final hidden state $\mathbf{h}_K$ of the CLIP image encoder are projected into an audio token $\boldsymbol{t}^a$ and an image token $\boldsymbol{t}^v$, respectively. VGSP refines $\boldsymbol{t}^a$ into $\boldsymbol{t}^{\hat{a}}$ by preserving scene-consistent candidate components under the guidance of $\boldsymbol{t}^v$, and the refined token is passed through an MLP and the CLIP text encoder to produce the global audio embedding $\mathbf{A}$. The grounder takes $\mathbf{A}$ and intermediate hidden states $\mathbf{h}_3, \mathbf{h}_7, \mathbf{h}_9$ as inputs and predicts a spatial mask $\mathbf{M}^G$, from which image-level and feature-level visual representations $\boldsymbol{v}^I$ and $\boldsymbol{v}^F$ are extracted. Then, the alignment objectives based on CFSA jointly optimize InfoNCE and MSE losses with a shared learnable temperature to perform progressive audio–visual alignment at the image level ($\mathcal{L}_I^\text{CFSA}$) and feature level ($\mathcal{L}_F^\text{CFSA}$).}
    \label{fig:framework}
    \vspace{-5mm}
\end{figure*}

\subsection{Prior-Guided Sound Source Localization}
Learning audio–visual correspondence from paired inputs alone can leave ambiguity in distinguishing sounding objects from silent objects and unrelated background regions. To reduce this ambiguity, SSL methods have incorporated additional spatial structure and pretrained semantic knowledge into the localization process. Such guidance ranges from object-level spatial constraints to vision–language representations and contextual reasoning.

At the spatial level, object proposals provide explicit candidate regions for sound source localization. Xuan et al.~\cite{xuan2022proposal} introduce a proposal-based paradigm that uses a global response map as an unsupervised spatial constraint to weight proposals and formulates object-level localization as a multiple instance learning problem. In parallel, Active Contrastive Set Mining (ACSM)~\cite{xuan2022active} addresses unreliable contrastive supervision by mining informative and diverse negatives for audio–visual instance discrimination. Their subsequent framework~\cite{xuan2024robust} incorporates ACSM into proposal-based SSL, combining object-level localization with contrastive-set construction that mitigates faulty negatives.

Beyond spatial structure, pretrained vision–language models provide semantic knowledge for associating audio signals with visual regions. ACL-SSL~\cite{ACL} maps audio signals into the CLIP~\cite{CLIP} text embedding space and uses the resulting audio-driven embeddings to condition a pretrained CLIPSeg~\cite{CLIPSeg} grounder. Building on this framework, SouPLe~\cite{SOUPLE} replaces fixed prompt contexts with learnable context tokens that incorporate visual features, adapting the audio-driven representation to the input scene.

More recently, large language models (LLMs) and multimodal large language models (MLLMs) have extended semantic guidance to explicit scene descriptions and object-level reasoning. Um et al.~\cite{um2025object} use MLLM-generated contextual descriptions to distinguish sounding foreground objects from silent background objects and guide object-aware audio–visual learning. Park et al.~\cite{park2026hearing} extend CLIP-based SSL by distilling LLM-derived object-aware scene understanding into the model through additional training supervision. Beyond training-time guidance, Park and Kim~\cite{park2026generate} introduce a training-free generation–analysis–refinement framework that evaluates audio–visual consistency and refines sound-source predictions through MLLM reasoning.

The proposed framework also leverages pretrained CLIP and CLIPSeg representations for audio–visual grounding. However, it differs from existing prior-guided approaches in how visual information is incorporated into audio–visual alignment. Specifically, the visual representation of the current scene is used to selectively regulate the contribution of audio components within the global audio representation before alignment. Thus, the proposed method focuses on controlling which audio components participate in alignment, rather than introducing an additional form of spatial or semantic prior.


\section{PRELIMINARIES: Baseline Sound Source Localization Framework}

This section briefly reviews the baseline SSL framework~\cite{ACL} adopted in this work. The baseline summarizes the entire audio signal into a single global representation and aligns it with visual representations of the input image by leveraging the cross-modal alignment capability of CLIP~\cite{CLIP}. By projecting audio signals into the CLIP text embedding space, the framework enables audio-visual correspondence learning through semantic similarity. This design serves as the reference framework for the proposed Visual-Guided Selective Perception (VGSP) and Coarse-to-Fine Semantic Alignment (CFSA).

\textbf{Framework Overview.}
The baseline consists of three components: (i) an \emph{Audio-Driven Embedder} that projects audio signals into the CLIP text embedding space, (ii) an \emph{Audio-Visual Grounder} that predicts sound-source regions using a pretrained text-conditioned segmentation model, and (iii) an \emph{Audio-Visual Alignment} module that aligns audio and visual representations via contrastive learning.

\subsection{Problem Definition}
Let $\mathcal{D}=\{(v_i,a_i)\}_{i=1}^{N}$ denote the training set, where $v_i\in\mathbb{R}^{3\times H\times W}$ is an image and $a_i\in\mathbb{R}^{T}$ is a fixed-length audio signal. Given an image-audio pair $(v_i,a_i)$, the objective of Sound Source Localization is to estimate the image region corresponding to the sound source. For simplicity, a single image and audio input are denoted by $v$ and $a$, respectively.

\subsection{Audio-Driven Embedder}
The baseline model~\cite{ACL} encodes the input audio signal into a global representation. The audio signal $a$ is processed by a pretrained audio tokenizer~\cite{BEATs} to produce an audio token sequence $\mathbf{F}^a := \texttt{Tok}_a(a) \in \mathbb{R}^{T_a \times D_a}$, where $T_a$ is the token sequence length and $D_a$ is the token dimensionality. This sequence is transformed through linear layers with GeLU activations~\cite{GELU} and an attention pooling layer, yielding a global audio token $\mathbf{E}^a \in \mathbb{R}^{D}$ with $D=512$.

The global audio token is concatenated with a placeholder text token and fed into the CLIP text encoder~\cite{CLIP} to obtain the global audio embedding $\mathbf{A} := \texttt{Enc}_t([P_\text{hold};\mathbf{E}^a]) \in \mathbb{R}^{D}$, which serves as the global conditioning representation for sound source grounding and audio-visual alignment.

\subsection{Audio-Visual Grounder}
The Audio-Visual Grounder estimates image regions likely to generate the given audio signal, conditioned on the global audio embedding $\mathbf{A}$. A pretrained text-prompt-based segmentation model, CLIPSeg~\cite{CLIPSeg}, is adopted as the Grounder, which segments semantically corresponding image regions using a text-prompt embedding, where the global audio embedding $\mathbf{A}$ is used as the prompt. Since the Grounder internally relies on intermediate representations of the CLIP image encoder~\cite{CLIP}, hidden states extracted from the CLIP image encoder are used as visual inputs.

Given an input image $v \in \mathbb{R}^{3 \times H \times W}$, the CLIP image encoder produces a set of intermediate hidden states,
\begin{equation}
    \{\mathbf{h}_{(k)}\}_{k=1}^{K}, \quad \mathbf{h}_{(k)} \in \mathbb{R}^{T_v \times D_v},
\end{equation}

where $T_v$ denotes the number of spatial patch tokens and $D_v$ denotes the feature dimensionality. Following the original CLIPSeg configuration~\cite{CLIPSeg}, the Grounder employs the intermediate hidden states indexed by $\mathcal{G}=\{3,7,9\}$, i.e., $\mathbf{h}_{3}$, $\mathbf{h}_{7}$, and $\mathbf{h}_{9}$, from the CLIP image encoder, which produces $K=12$ hidden states in total. These states are selected from different depths of the encoder, enabling the incorporation of both lower- and mid-level spatial cues and higher-level semantic cues for mask prediction.
Conditioned on the global audio embedding $\mathbf{A}$ and visual features selected from layers indexed by $\mathcal{G}$, the Grounder predicts a spatial mask
\begin{equation}
    \mathbf{M}^{G} = \texttt{G}(\{\mathbf{h}_{(k)}\}_{k \in \mathcal{G}}; \mathbf{A}) \in \mathbb{R}^{H \times W},
\end{equation}
which highlights image regions corresponding to the sound source and is subsequently used to selectively extract sound-source-related visual features. The Grounder is kept frozen throughout training, and no additional parameter learning or fine-tuning is performed.

\subsection{Audio–Visual Alignment}
In the Audio-Visual Alignment stage, visual representations are extracted using the sound-source mask predicted by the Grounder and aligned with the global audio embedding $\mathbf{A}$ via contrastive learning. In the baseline design, alignment is performed at both the image and feature levels.

\textbf{Image-level Alignment.}
For image-level alignment, the mask $\mathbf{M}^{G}$ predicted by the Grounder is first transformed to construct an image-level mask. Specifically, a linear transformation with learnable scalar parameters $w$ and $b$ is applied:

\begin{equation}
    \mathbf{M}^I = w\cdot \mathbf{M}^G + b
\end{equation}

This mask is applied element-wise to the input image $v$, preserving visual information in sound-source regions while attenuating background regions. The resulting masked image is encoded by the image encoder to produce a global visual embedding
\begin{equation}
    \boldsymbol{v}^I = \texttt{Enc}_v(\mathbf{M}^I \odot v) \in \mathbb{R}^D
\end{equation}
Given a batch size $B$, the image-level similarity matrix $\mathbf{S}^I \in \mathbb{R}^{B \times B}$ is defined as
\begin{equation}
    S^I_{i,j} := \cos(\boldsymbol{v}^I_i, \mathbf{A}_j)= \frac{(\boldsymbol{v}^I_i)^{\top}\mathbf{A}_j}{||\boldsymbol{v}^I_i||_2 ||\mathbf{A}_j||_2}
\end{equation}
where each element $S^I_{i,j}$ represents the image-level similarity between the $i$-th image and the $j$-th audio.

A symmetric InfoNCE loss that considers both image-to-audio and audio-to-image directions is applied:
\begin{equation}
    \resizebox{0.5\columnwidth}{!}{$
    \begin{aligned}
        \mathcal{L}_I = InfoNCE(\mathbf{S}^I) \\ = -\frac{1}{\text{2B}}\sum^B_i\text{log}\frac{\text{exp}({S}^{I}_{i,i}/\tau)}{\sum^B_j \text{exp}({S}^{I}_{i,j}/\tau)} \\
        \quad - \frac{1}{\text{2B}}\sum^B_i\text{log}\frac{\text{exp}({S}^{I}_{i,i}/\tau)}{\sum^B_j \text{exp}({S}^{I}_{j,i}/\tau)} 
    \end{aligned}
    $}
    \label{eq:infonce}
\end{equation}
where $\tau$ is a temperature parameter. Image-level alignment captures global semantic correspondence between the audio signal and the image.

\textbf{Feature-level Alignment.}
Feature-level alignment leverages finer-grained visual information than image-level alignment. The mask $\mathbf{M}^{G}$ predicted by the Grounder is first normalized using min–max normalization and soft-thresholding to obtain a feature-level mask $\mathbf{M}^{F}$ that more clearly emphasizes the sound-source region. The mask $\mathbf{M}^{F}$ is then interpolated to match the spatial resolution of the visual feature maps.

Let $\mathbf{V}^D = \texttt{Enc}_v^{\text{feat}}(v) \in \mathbb{R}^{D \times h \times w}$ denote spatial visual features extracted from an intermediate layer of the image encoder. The feature-level visual embedding $\boldsymbol{v}^F \in \mathbb{R}^D$ is computed by spatially weighted average pooling:
\begin{equation}
\resizebox{0.4\columnwidth}{!}{$
\begin{aligned}
    \boldsymbol{v}^{F} = \frac{\sum_{p,q} \mathbf{M}^{F}_{p,q} \cdot \mathbf{V}^D_{:,p,q}}{\sum_{p,q} \mathbf{M}^{F}_{p,q}}
\end{aligned}
$}
\end{equation}
where $p$ and $q$ index spatial locations on the feature map, and $\mathbf{V}^D_{:,p,q}$ denotes the local visual feature vector at that location.

The feature-level similarity matrix $\mathbf{S}^F \in \mathbb{R}^{B \times B}$ is defined as $S^F_{i,j} := \cos(\boldsymbol{v}^F_i, \mathbf{A}_j)$, and the same symmetric InfoNCE~\cite{InfoNCE} loss is applied:
\begin{equation}
    \mathcal{L}_F= InfoNCE(\mathbf{S}^F)
\end{equation}
Feature-level alignment improves robustness to background regions by jointly utilizing masks induced from other samples within the batch.

\subsection{Inference}
At inference time, given an image-audio pair, the Grounder outputs a spatial mask $\mathbf{M}^{G} \in \mathbb{R}^{H \times W}$ indicating the estimated sound-source location. Unlike training, the parameters $w$ and $b$ are fixed, and the final localization mask is computed as
\begin{equation}
\resizebox{0.4\columnwidth}{!}{$
\mathbf{M}^{\text{out}} = \sigma(\mathbf{M}^{G} + b/w)
$}
\end{equation}
where $\sigma$ denotes the sigmoid function. The resulting mask $\mathbf{M}^{\text{out}}$ is used as the final localization output.

\subsection{Training Objectives}
During training, image-level and feature-level alignment losses are combined with a regularization term that controls the scale of the image-level mask:
\begin{equation}
\resizebox{0.7\columnwidth}{!}{$
\mathcal{L}_{Reg} = \sum_i \lVert p^+ - \bar{\mathbf{M}}^I_{i,i} \rVert_1
+ \sum_{i \neq j} \lVert p^- - \bar{\mathbf{M}}^I_{i,j} \rVert_1 .
$}
\end{equation}
Here, $\bar{\mathbf{M}}^I_{i,j}$ denotes the spatial average of the image-level mask for the image-audio pair $(i,j)$, while $p^+$ and $p^-$ are hyperparameters specifying prior target mask areas for positive and negative pairs, respectively. The final training objective is defined as
\begin{equation}
\resizebox{0.45\columnwidth}{!}{$
\mathcal{L}_{\text{Train}} = \mathcal{L}_{I} + \mathcal{L}_{F} + \mathcal{L}_{Reg}.
$}
\end{equation}


\section{Key Components of Our Method}
\subsection{Visual-Guided Selective Perception} 
Visual-Guided Selective Perception (VGSP) is integrated into the Audio-Driven Embedder of the baseline model~\cite{ACL} and refines the global audio embedding $\mathbf{A}$ toward scene-consistent audio candidates. Following the baseline Audio-Driven Embedder, VGSP first extracts audio features $\mathbf{F}^a$ from the input audio $a$. In addition, to obtain scene information, the last hidden state of the CLIP image encoder, denoted as $\mathbf{h}_{K}$, is extracted. The final hidden state $\mathbf{h}_{K}$ is selected as it provides the most compact and semantically enriched representation of the overall scene, making it suitable for scene-level semantic guidance in VGSP. Then, attention pooling and an MLP are applied to $\mathbf{F}^a$ and $\mathbf{h}_{K}$, respectively, producing an audio token $\boldsymbol{t}^a \in \mathbb{R}^{D_t}$ and an image token $\boldsymbol{t}^v \in \mathbb{R}^{D_t}$, where the token dimension is set to $D_t=768$.

These two tokens are used to learn a token-level correspondence that identifies audio components semantically related to the scene. Notably, this token correspondence learning is not intended to perform the final audio-visual alignment; rather, it serves as a preprocessing step that establishes the semantic basis for the subsequent projection and similarity-based reweighting, providing a meaningful criterion for separating scene-relevant from scene-irrelevant audio components. Based on the learned correspondence, the audio token is projected onto the direction of the image token according to Eq.~\ref{eq:proj}, yielding a scene-aligned audio component $\boldsymbol{t}^a_{rel} \in \mathbb{R}^{D_t}$. The remaining component is obtained by subtraction, i.e., $\boldsymbol{t}^a_{oth} = \boldsymbol{t}^a - \boldsymbol{t}^a_{rel} \in \mathbb{R}^{D_t}$.

\begin{equation}
\resizebox{0.555\columnwidth}{!}{$
\begin{aligned}
   \boldsymbol{t}^a_{rel} = \texttt{Proj}_{\boldsymbol{t}^v}(\boldsymbol{t}^a) = \bigr(\frac{\boldsymbol{t}^a \cdot \boldsymbol{t}^v}{||\boldsymbol{t}^v||_2^2} \bigl) \boldsymbol{t}^v
\end{aligned}
$}
\label{eq:proj}
\end{equation}

To make scene-consistent components more salient within the audio token, the cosine similarity between the audio and image tokens is computed as
\begin{equation}
    S^t := \cos(\boldsymbol{t}^a,\boldsymbol{t}^v)
      = \frac{(\boldsymbol{t}^a)^\top \boldsymbol{t}^v}{\|\boldsymbol{t}^a\|_2\|\boldsymbol{t}^v\|_2}.
\end{equation}
Then, following Eq.~\ref{eq:highlight}, the scene-aligned component and the residual component are reweighted to reconstruct the audio token:
\begin{equation}
\resizebox{0.85\columnwidth}{!}{$
\begin{aligned}
    \boldsymbol{t}^{\hat{a}} = (1+S^t)\boldsymbol{t}^a_{rel} + (1-S^t)\boldsymbol{t}^a_{oth} , \quad \boldsymbol{t}^{\hat{a}} \in \mathbb{R}^{D_t}
\end{aligned}
$}
\label{eq:highlight}
\end{equation}
In this formulation, $\boldsymbol{t}^v$ is not fused with or added to the audio representation. Instead, it serves as the reference direction for decomposing $\boldsymbol{t}^a$ into $\boldsymbol{t}_{rel}^a$ and $\boldsymbol{t}_{oth}^a$. Both components are obtained from the original audio token, and Eq. (\ref{eq:highlight}) adjusts their relative contributions according to $S^t$. Thus, even when the scene contains multiple potentially sound-producing objects or visually salient but silent objects, their visual features are not directly incorporated into the audio representation. Any influence of the visual token on the reconstructed audio token is mediated by its correspondence with the input audio representation, rather than by visual presence or saliency alone.

Moreover, as $S^t$ is a cosine similarity bounded in $[-1, 1]$, the reweighting coefficients $(1+S^t)$ and $(1-S^t)$ are both bounded in $[0, 2]$, preventing either component from being amplified without bound. The resulting reconstructed audio token $\boldsymbol{t}^{\hat{a}}$ is subsequently passed through an MLP and fed into the CLIP text encoder to obtain the global audio embedding $\mathbf{A}$, which retains scene-consistent candidate audio information.

During training, the VGSP reweighting in Eq.~(\ref{eq:highlight}) is applied only to semantically matched positive audio--image pairs, since applying it to unmatched pairs could introduce spurious audio--visual associations. At inference time, the same projection and reweighting procedure is applied to the given input pair: when the pair is semantically matched, VGSP refines the global audio embedding toward scene-consistent candidates, whereas when the pair is mismatched, the token similarity tends to become non-positive and suppresses unnecessary activation in the localization map.

By narrowing the global audio representation to scene-consistent candidates, VGSP provides a favorable initialization for the subsequent CFSA-based alignment stage. Note that these scene-consistent candidates do not by themselves determine final localization relevance; rather, they form an intermediate candidate representation that is more likely to contain components related to the true sound source, allowing CFSA to exploit source-related cues more effectively.


\subsection{Coarse-to-Fine Semantic Alignment}
\label{sec:cfsa} 

VGSP refines the global audio representation by narrowing it to scene-consistent candidates, pre-filtering audio information at the scene level prior to alignment. However, the refined representation remains largely scene-level and may still contain both target-source-related and residual components, so that the scene-level refinement provided by VGSP does not necessarily establish source-level alignment.

If a single-stage alignment objective is applied in this setting, it can be sufficient to establish scene-level semantic correspondence, but it does not explicitly encourage a gradual narrowing of the alignment focus toward sound-source-related components within the scene-level representation. Therefore, achieving source-level audio–visual alignment requires not merely strengthening alignment, but introducing a mechanism that progressively adjusts alignment difficulty and shifts the alignment focus from the scene level to the source level.

In this regard, fine-grained audio–visual alignment is not defined as “stronger alignment,” but as a progressive process that narrows the alignment focus from the scene level to the target source level within the VGSP-refined representation. From this perspective, \textbf{Coarse-to-Fine Semantic Alignment (CFSA)} is introduced as the key alignment mechanism that naturally extends VGSP to achieve source-level audio–visual alignment.

CFSA is designed around a temperature annealing mechanism that induces soft-to-hard alignment, motivated by Deterministic Annealing (DA)~\cite{DA}. DA performs relatively smooth (soft) optimization at a high temperature in the early stage to form stable global structure, and then gradually lowers the temperature to converge to a more fine-grained (hard) solution. By incorporating this principle into audio–visual alignment, CFSA encourages the alignment focus to progressively shift from the scene level to the source level throughout training.

To implement this coarse-to-fine shift, CFSA explicitly defines semantic consistency between the post-VGSP audio representation and the corresponding visual representation in the form of a similarity distribution, and directly optimizes it. Specifically, $\mathbf{A}^e$ and $\boldsymbol{v}^e$ denote the audio and visual embeddings at the corresponding alignment level to which CFSA is applied, respectively, and their correspondence is modeled through the similarity structure between embeddings.

Given a batch size $B$, the similarity matrix $\mathbf{S} \in \mathbb{R}^{B \times B}$ over audio–image embedding pairs is defined as
\begin{equation}
    S_{i,j} := \cos(\boldsymbol{v}^e_i, \mathbf{A}^e_j)
\end{equation}
Here, $\boldsymbol{v}^e_i$ and $\mathbf{A}^e_j$ denote embeddings extracted from the $i$-th image and the $j$-th audio, respectively. CFSA computes the alignment loss from this similarity matrix, thereby controlling the alignment focus through the evolution of similarity distributions rather than manipulating the embedding space.

To progressively adjust alignment difficulty during training, the CFSA loss is formulated using a learnable temperature parameter $w_{\text{temp}}$, which directly controls the sharpness of the audio–visual similarity distribution and encourages the alignment focus to move from coarse to fine. To this end, CFSA combines a symmetric InfoNCE loss and an MSE term, and both terms share the same $w_{\text{temp}}$:
\begin{equation}
\resizebox{0.65\columnwidth}{!}{$
\begin{aligned}
    \mathcal{L}_{\text{CFSA}}(\mathbf{S})  =  
     &-\frac{1}{\text{2B}}\sum^B_i\text{log}\frac{\text{exp}({S}_{i,i}/w_{\text{temp}})}{\sum^B_j \text{exp}({S}_{i,j}/w_{\text{temp}})} \\
     &- \frac{1}{\text{2B}}\sum^B_i\text{log}\frac{\text{exp}({S}_{i,i}/w_{\text{temp}})}{\sum^B_j \text{exp}({S}_{j,i}/w_{\text{temp}})}  \\
     &+ \frac{1}{\text{B}}\sum^B_i||\frac{\boldsymbol{v}_{i}^e - \mathbf{A}_i^e}{w_{\text{temp}}}||^2
\end{aligned}
$}
\label{eq:cfsa}
\end{equation}

\noindent In Eq.~(\ref{eq:cfsa}), the first two lines correspond to the symmetric InfoNCE term and the third line to the MSE term, with both terms sharing the same $w_{\text{temp}}$ within each CFSA objective; independent temperature parameters are used across alignment levels.

\begin{table}[t]
    \centering
    \caption{Quantitative results on VGG-SS and Flickr-SoundNet-Test.}
    \label{tab:quantitative}
    \begin{adjustbox}{width=\linewidth}
    \begin{tabular}{l|c|cc|cc}
    \toprule
    \multirow{2}{*}{\textbf{Method}} & \multirow{2}{*}{\textbf{OGL}} & \multicolumn{2}{c|}{\textbf{VGG-SS}} & \multicolumn{2}{c}{\textbf{Flickr-SoundNet}} \\
     & & \textbf{cIoU $\uparrow$} & \textbf{AUC $\uparrow$} & \textbf{cIoU $\uparrow$} & \textbf{AUC $\uparrow$} \\ 
    \midrule
    \midrule
    Attention10k~\cite{LVS} & & 18.50 & 30.20 & 66.00 & 55.80 \\
    CoarseToFine~\cite{coarsetofine} & & 29.10 & 34.80 & - & - \\
    LCBM~\cite{LCBM} & & 32.20 & 36.60 & - & - \\
    LVS~\cite{vggss} & & 34.40 & 38.20 & 71.90 & 58.20 \\
    SSPL~\cite{SSPL} & & 33.90 & 38.00 & 76.70 & 60.50 \\
    HardPos~\cite{HardPos} & & 34.60 & 38.00 & 76.80 & 59.20 \\
    SSL-TIE~\cite{SSL_TIE} &  & 38.63 & 39.65 & 79.50 & 61.20 \\
    EZ-VSL~\cite{EZ_VSL} & \cmark & 38.85 & 39.54 & 83.94 & 63.60 \\
    SLAVC~\cite{MO} & \cmark & 39.80 & - & \textbf{86.00} & - \\
    MarginNCE~\cite{marginnce} & \cmark & 39.78 & 40.01 & \underline{85.14} & 64.55 \\
    HearTheFlow~\cite{HTF} & \cmark & 40.24 & 40.23 & 84.80 & 64.00 \\
    FNAC~\cite{FNAC} & \cmark & 41.85 & 40.80 & \underline{85.14} & 64.30 \\
    Alignment~\cite{alignment} & \cmark & 42.96 & 41.57 & 84.40 & 65.14 \\
    JSA~\cite{JSA} & \cmark & 42.56 & 42.46 & 84.80 & 64.82 \\
    ACL-SSL~\cite{ACL} &  & 49.46 & 46.32 & 80.80 & 64.62 \\
    SouPLe~\cite{SOUPLE} & & \underline{53.21} & \underline{48.15} & 84.80 & \underline{67.64} \\
    \rowcolor{blue!20}\textbf{Ours} &  & \textbf{57.99} & \textbf{51.20} & \textbf{86.00} & \textbf{68.26} \\
    \bottomrule
    \end{tabular}
    \end{adjustbox}
    \vspace{-5mm}
\end{table}

The learnable temperature parameter $w_{\text{temp}}$ serves as a control parameter for coarse-to-fine alignment rather than a mere scaling factor. When $w_{\text{temp}}$ is relatively large at early training stages, the similarity distribution becomes smooth, so that gradient signals are distributed broadly across multiple candidates, enabling stable formation of coarse scene-level alignment structure. As training proceeds, the loss dynamics encourage the temperature parameter to decrease, sharpening the similarity distribution and concentrating the contrastive gradients on hard negatives while the MSE term reinforces positive-pair alignment. This progressively shifts the alignment focus from scene-level correspondence toward source-level correspondence. This temperature annealing behavior is consistent with Deterministic Annealing and allows CFSA to realize coarse-to-fine alignment in a stable manner.

The temperature trajectories of the independent learnable temperature parameters used at each alignment level (i.e., $w_{\text{temp}}^{tok}$, $w_{\text{temp}}^{I}$, and $w_{\text{temp}}^{F}$ for the token-, image-, and feature-level objectives) consistently decrease over training, as reported in the Supplementary Material. This empirical observation is consistent with the supplementary analysis of a generic CFSA temperature $w_{\text{temp}}$, where the same analysis applies independently to each level-specific objective, and supports the observation that the intended coarse-to-fine alignment behavior occurs consistently across alignment levels.


\begin{table}[t]
    \centering
    \caption{Quantitative results on Heard-110 and Unheard-110.}
    \label{tab:heard}
    \begin{adjustbox}{width=1.0\linewidth}
    \begin{tabular}{l|c|cc|cc}
    \toprule
    \multirow{2}{*}{\textbf{Method}} & \multirow{2}{*}{\textbf{OGL}} & \multicolumn{2}{c|}{\textbf{Heard-110}} & \multicolumn{2}{c}{\textbf{Unheard-110}} \\
     & & \textbf{cIoU $\uparrow$} & \textbf{AUC $\uparrow$} & \textbf{cIoU $\uparrow$} & \textbf{AUC $\uparrow$} \\ 
    \midrule
    \midrule
    LVS~\cite{vggss} & & 28.90 & 36.20 & 26.30 & 34.70 \\
    EZ-VSL~\cite{EZ_VSL} & \cmark & 37.25 & 38.97 & 39.57 & 39.60 \\
    SLAVC~\cite{MO} & \cmark & 38.22 & - & 38.87 & - \\
    FNAC~\cite{FNAC} & \cmark & 39.54 & 39.83 & 42.91 & 41.17 \\
    Alignment~\cite{alignment
    } & \cmark & 41.85 & 40.93 & 42.94 & 41.54 \\
    JSA~\cite{JSA} & \cmark & 41.50 & 41.60 & 43.11 & 42.04 \\
    ACL-SSL~\cite{ACL} &  & 48.44 & 45.06 & 41.98 & 41.55 \\
    SouPLe~\cite{SOUPLE} & & \underline{54.76} & \underline{48.86} & \underline{48.40} & \underline{46.24} \\
    \rowcolor{blue!20}\textbf{Ours} &  & \textbf{58.11} & \textbf{50.52} & \textbf{55.88} & \textbf{49.84} \\
    \bottomrule
    \end{tabular}
    \end{adjustbox}
    \vspace{-5mm}
\end{table}

\vspace{-1.5mm}

\subsection{Training Objectives}
The training objective is defined by replacing the InfoNCE-based alignment losses $\mathcal{L}_{I}$ and $\mathcal{L}_{F}$ in the baseline objective $\mathcal{L}_{\text{Train}}$ with their CFSA-based counterparts at the same alignment stages. 

In addition, an auxiliary loss $\mathcal{L}_{tok}$ is incorporated to enforce representation alignment between the audio token $\boldsymbol{t}^a$ and the image token $\boldsymbol{t}^v$ used in VGSP. The loss $\mathcal{L}_{tok}$ is designed to encourage audio-visual alignment at the token level and follows the same formulation as the CFSA alignment loss defined in Eq.~(\ref{eq:cfsa}). Jointly optimizing $\mathcal{L}_{tok}$ with the other objectives encourages $\boldsymbol{t}^a$ and $\boldsymbol{t}^v$ to become semantically consistent in a shared representation space, which ensures that the token similarity $S^t$ used in VGSP captures semantically meaningful audio–visual correspondence, thereby reducing the risk of emphasizing scene-relevant audio components in an incorrect direction. 

The overall objective is given by
\begin{equation}
\resizebox{0.7\columnwidth}{!}{$
\begin{aligned}
    \mathcal{L}_\text{total} =  \mathcal{L}_{I}^\mathrm{CFSA} + \mathcal{L}_{F}^\mathrm{CFSA} + \mathcal{L}_{tok} + \mathcal{L}_{Reg}
\end{aligned}
$}
\label{eq:final}
\end{equation}
\vspace{-3mm}

\noindent The CFSA formulation in Eq.~(\ref{eq:cfsa}) is instantiated at three representation levels by setting the embedding pair $(\boldsymbol{v}^e,\mathbf{A}^e)$ to $(\boldsymbol{t}^v,\boldsymbol{t}^a)$, $(\boldsymbol{v}^I,\mathbf{A})$, and $(\boldsymbol{v}^F,\mathbf{A})$ for $\mathcal{L}_{tok}$, $\mathcal{L}_{I}^{\text{CFSA}}$, and $\mathcal{L}_{F}^{\text{CFSA}}$, respectively. Each objective uses a level-specific learnable temperature, which is shared by the InfoNCE and MSE terms within that objective.

These four loss terms are jointly optimized but serve distinct and interdependent roles within the overall framework. $\mathcal{L}_{tok}$ serves as a token-level calibration objective: by aligning $\boldsymbol{t}^a$ and $\boldsymbol{t}^v$, it ensures that the token similarity $S^t$ reflects semantically meaningful audio-visual correspondence, which directly determines the projection and reweighting behavior of VGSP.  The refined audio embedding $\mathbf{A}$ produced by VGSP then serves as the input to both $\mathcal{L}_I^\text{CFSA}$ and $\mathcal{L}_F^\text{CFSA}$, meaning that the quality of token-level alignment in $\mathcal{L}_{tok}$ propagates through VGSP and directly affects the subsequent alignment stages. In parallel, $\mathcal{L}_{Reg}$ acts as a structural regularizer that controls the scale of the image-level mask $\mathbf{M}^I$ derived from $\mathbf{M}^G$, preventing it from collapsing or expanding excessively. Since $\boldsymbol{v}^I$ and $\boldsymbol{v}^{F}$ are both derived from $\mathbf{M}^{G}$, $\mathcal{L}_{Reg}$ indirectly stabilizes the visual targets on which $\mathcal{L}_I^\text{CFSA}$ and $\mathcal{L}_F^\text{CFSA}$ depend. Together, $\mathcal{L}_{tok}$ and $\mathcal{L}_{Reg}$ thus play supporting roles that condition the effectiveness of the image-level and feature-level audio–visual alignment objectives, $\mathcal{L}_I^\text{CFSA}$ and $\mathcal{L}_F^\text{CFSA}$.


\begin{table}[t]
    \centering
    \caption{Quantitative results on the Audio-Visual Segmentation Benchmarks.}
    \label{tab:avs}
    \resizebox{1.0\linewidth}{!}{
    \begin{tabular}{llcccc}
        \toprule
        
         & \textbf{Method} & \textbf{mIoU $\uparrow$} & \textbf{F-Score $\uparrow$} 
        & \textbf{mIoU $\uparrow$} & \textbf{F-Score $\uparrow$} \\
        & & \multicolumn{2}{c}{\textbf{Single Source}} &  \multicolumn{2}{c}{\textbf{Multi Source}}  \\
        \midrule
        \multirow{8}{*}{\rotatebox[origin=c]{90}{\textbf{AVSBench}}} & SLAVC~\cite{MO} & 28.10 & 34.60 & 24.37 & 25.56 \\
        & MarginNCE~\cite{marginnce}  & 33.27 & 45.33 & 27.31 & 31.56 \\
        & FNAC~\cite{FNAC} & 27.15 & 31.40 & 21.98 & 22.50 \\
        & Alignment~\cite{alignment} & 29.60 & 35.90 & - & - \\
        & JSA~\cite{JSA} & 31.33 & 44.30 & 24.73 & 36.56 \\
        & ACL-SSL~\cite{ACL} & 59.76 & 69.03 & \textbf{41.08} & \textbf{46.67} \\
        & SouPLe~\cite{SOUPLE} & \underline{62.89} & \underline{71.47} & \underline{38.96} & \underline{43.30} \\
        & \cellcolor{blue!20}\textbf{Ours} & \cellcolor{blue!20}\textbf{65.08} & \cellcolor{blue!20}\textbf{74.48} & \cellcolor{blue!20}{38.89} & \cellcolor{blue!20}{43.28} \\
        \midrule
        \midrule
        \multirow{9}{*}{\rotatebox[origin=c]{90}{\textbf{VPO}}} & LVS~\cite{vggss} & 20.30 & 25.50 & 17.80 & 22.70 \\
        & EZ-VSL~\cite{EZ_VSL} & 20.00 & 25.30  & 18.50 & 23.40 \\
        & SSL-TIE~\cite{SSL_TIE} & 21.00 & 26.40  & 19.10 & 24.00 \\
        & SLAVC~\cite{MO} & 20.60 & 25.80  & 18.70 & 23.60 \\
        & MarginNCE~\cite{marginnce}  & 20.80 & 26.10  & 19.20 & 24.10 \\
        & FNAC~\cite{FNAC} & 21.10 & 26.30  & 19.10 & 24.00 \\
        & Alignment~\cite{alignment} & 21.00 & 26.30  & 19.70 & 24.60 \\
        & ACL-SSL~\cite{ACL} & \underline{32.80} & \underline{37.70}  & \underline{34.30} & \underline{40.00} \\
        & \cellcolor{blue!20}\textbf{Ours} & \cellcolor{blue!20}\textbf{44.10} & \cellcolor{blue!20}\textbf{48.90}  & \cellcolor{blue!20}\textbf{40.60} & \cellcolor{blue!20}\textbf{45.40} \\
        \bottomrule
    \end{tabular}}
    \vspace{-5mm}
\end{table}

\section{Experiments}
\subsection{Datasets and Experimental Setup}
\label{sec:data_and_imple}
\textbf{Datasets.} 
The model is trained on a 144K subset of VGGSound~\cite{vggsound}, a dataset containing approximately 200K audio–visual video clips. Evaluation is performed on VGG-SS~\cite{vggss} and Flickr-SoundNet-Test~\cite{LVS, flickr, flickr2}, which provide bounding-box annotations for sound sources and contain approximately 5K and 250 samples, respectively. Additional evaluations are conducted on VGG-SS OpenSet, AVSBench~\cite{AVSBench}, VPO~\cite{VPO}, and Extended VGG-SS and Extended Flickr~\cite{MO} to assess performance under broader conditions.

Heard-110~\cite{vggss} is a VGGSound-based open-set benchmark comprising 110 training classes and 110 disjoint unseen classes for evaluation. AVSBench provides pixel-level binary masks with single-source (S4, $\sim$5K samples) and multi-source (MS3, $\sim$400 samples) settings. VPO pairs MS COCO images and pixel-level masks from 21 sound-related classes with audio clips sampled from VGGSound, forming synthetic audio–visual pairs. It includes single-source (VPO-SS, ~890 samples) and multi-source (VPO-MS, ~1.4K samples) settings. Extended VGG-SS and Extended Flickr further include negative audio–visual pairs to evaluate robustness under semantic mismatch.

\textbf{Implementation Details.} 
A frozen pretrained CLIP~\cite{CLIP} ViT-B/16 is used as the image encoder, with CLIPSeg~\cite{CLIPSeg} as the grounder and BEATs~\cite{BEATs} as the audio tokenizer. During training, the center frame of each video is resized to $352 \times 352$, and a 10-second audio segment sampled at 16 kHz is used as input. The model is trained for 14 epochs with a batch size of 8 on two NVIDIA RTX 3090 GPUs, using Adam with a learning rate and weight decay both set to $10^{-4}$. Each level-specific instance of the learnable temperature parameter $w_{\text{temp}}$ is initialized to 0.07.

\begin{table}[t]
    \centering
    \caption{Quantitative results on Extended VGG-SS and Extended Flickr.} 
    \label{tab:extended}
    \resizebox{1.0\linewidth}{!}{
    \begin{tabular}{lcccccc}
        \toprule
        \multirow{2}{*}{\textbf{Method}} &  \multicolumn{3}{c}{\textbf{Extended VGG-SS}} & \multicolumn{3}{c}{\textbf{Extended Flickr}} \\
        & \textbf{AP $\uparrow$} & \textbf{max-F1 $\uparrow$} & \textbf{LocAcc $\uparrow$} & \textbf{AP $\uparrow$} & \textbf{max-F1 $\uparrow$} & \textbf{LocAcc $\uparrow$} \\
        \midrule
        \midrule
        SLAVC~\cite{MO} & 32.95 & 40.00 & 37.79 & 51.63 & 59.10 & 83.60 \\
        MarginNCE~\cite{marginnce} & 30.58 & 36.80 & 38.25 & 57.99 & 61.80 & 83.94 \\
        FNAC~\cite{FNAC} & 23.48 & 33.70 & 39.50 & 50.40 & 62.30 & 84.73 \\
        Alignment~\cite{alignment} & 34.73 & 40.70 & 39.94 & 64.43 & 66.90 & 79.60 \\
        ACL-SSL~\cite{ACL} & 40.79 & 49.10 & 49.46 & {76.07} & {73.20} & 80.80 \\
        SouPLe~\cite{SOUPLE} & \underline{44.77} & \underline{53.00} & \underline{53.21} & \underline{80.25} & \textbf{83.11} & \underline{84.80} \\
        \rowcolor{blue!20}\textbf{Ours} & \textbf{47.77} & \textbf{57.30} & \textbf{57.99} & \textbf{84.45} & \underline{80.40} & \textbf{86.00} \\
        \bottomrule
    \end{tabular}
    }
    \vspace{-5mm}
\end{table}

\subsection{Quantitative Results}
\textbf{Flickr-SoundNet and VGG-SS.} 
This section compares the proposed method with various SSL approaches. All models are trained under the same setting on VGGSound-144K and evaluated on VGG-SS and SoundNet-Flickr-Test. As shown in Tab.~\ref{tab:quantitative}, the proposed method consistently outperforms prior approaches on both benchmarks, achieving state-of-the-art performance. Notably, both cIoU and AUC improve on VGG-SS and SoundNet-Flickr-Test, indicating that overall localization accuracy and stability are jointly enhanced. Moreover, strong performance is maintained even without using Object-Guided Localization (OGL) signals, suggesting that robust localization is achievable without additional supervisory cues. These results indicate that selectively reflecting scene-relevant audio components during alignment and progressively narrowing the alignment focus enable stable sound source localization despite acoustic heterogeneity commonly observed in real-world data.

\textbf{Openset Benchmark.}
Generalization is evaluated on the Heard-110 and Unheard-110 subsets. All models are trained using only the Heard-110 categories, while Unheard-110 contains categories that remain unseen during training. As reported in Tab.~\ref{tab:heard}, the proposed method outperforms existing approaches on both subsets without OGL signals. In particular, substantial gains in both cIoU and AUC are observed on Unheard-110, indicating that improvements are not merely transferred from seen categories. These results suggest that, by selectively incorporating semantically meaningful audio components in audio–visual alignment, the proposed method forms stable semantic correspondences for novel categories without relying on category-specific prior knowledge.

\begin{table}[t]
    \centering
    \caption{Ablation Results of VGSP and CFSA.} 
    \label{tab:ablation}
    \resizebox{1.0\linewidth}{!}{
    \begin{tabular}{lcc|cccccc}
    \toprule
    & \multirow{2}{*}{\textit{VGSP}} & \multirow{2}{*}{\textit{CFSA}} &  \multicolumn{2}{c}{\textbf{VGG-SS}} & \multicolumn{2}{c}{\textbf{AVS-S4}} & \multicolumn{2}{c}{\textbf{Ext. VGG-SS}} \\ 
    
     & & & \textbf{cIoU $\uparrow$} & \textbf{AUC $\uparrow$} & \textbf{mIoU $\uparrow$} & \textbf{F-Score $\uparrow$} & \textbf{AP $\uparrow$} & \textbf{max-F1 $\uparrow$} \\ 
     \hline
    (A)  & & & 49.46 & 46.32 & {59.76} & 69.03 & 40.79 & 49.10\\
    (B)  & \cmark & & \underline{55.43} & \underline{49.40} & \underline{64.73} & \underline{73.52} & \underline{45.12} & \underline{55.00}  \\
    \rowcolor{blue!20}(C)  & \cmark & \cmark & \textbf{57.99} & \textbf{51.20} & \textbf{65.08} & \textbf{74.48} & \textbf{47.77} & \textbf{57.30} \\
    \rowcolor{lightgray!40}
    \bottomrule
    \end{tabular}}
    \vspace{-5mm}
\end{table}

\textbf{Audio-Visual Segmentation Benchmarks.} 
Additional experiments are conducted on AVSBench and VPO to evaluate pixel-level segmentation performance. All models are trained on VGGSound-144K and evaluated in a zero-shot setting on both datasets. As shown in Tab.~\ref{tab:avs}, the proposed method consistently outperforms prior approaches and achieves the best segmentation performance in the single-source scenarios of both benchmarks. This indicates more accurate separation of regions directly corresponding to the sound source when a single source is present. In multi-source settings, performance degradation remains limited, and particularly on VPO, the proposed method exhibits clear improvements over previous methods. These results suggest that selectively reflecting scene-relevant audio components and maintaining precise alignment down to local levels enable stable pixel-level segmentation in single-source environments. In multi-source settings, while consistent improvements are observed on the VPO multi-source benchmark, performance on the AVSBench multi-source benchmark does not surpass SouPLe~\cite{SOUPLE} and ACL-SSL~\cite{ACL}, which we discuss further in Section~\ref{sec:discussion}.

\textbf{Extended Flickr and Extended VGG-SS.} 
Conventional SSL benchmarks are typically designed under the assumption that sound-emitting objects are always present within the scene, making it difficult to sufficiently assess false positives in cases such as silent objects, off-screen sound sources, or audio–visual semantic mismatch. To address this limitation, Extended VGG-SS and Extended Flickr explicitly include inaudible frames, non-visual sound sources, and audio–visual mismatched pairs, and provide evaluation criteria requiring models to refrain from localization under such conditions. Therefore, these benchmarks evaluate not only localization accuracy but also suppression capability under non-alignable inputs.

As shown in Tab.~\ref{tab:extended}, the proposed method achieves strong performance on both extended benchmarks and improves most evaluation metrics over prior methods. In particular, unnecessary activations are effectively suppressed under semantic mismatch, inaudible, and non-visual conditions, indicating a clearer distinction between cases where localization should and should not be performed. These results suggest that selectively reflecting alignment-relevant audio components enables robust minimization of false positives even when semantic correspondence is absent.

\begin{figure*}[!t]
    \centering
    \includegraphics[width=1.0\linewidth]{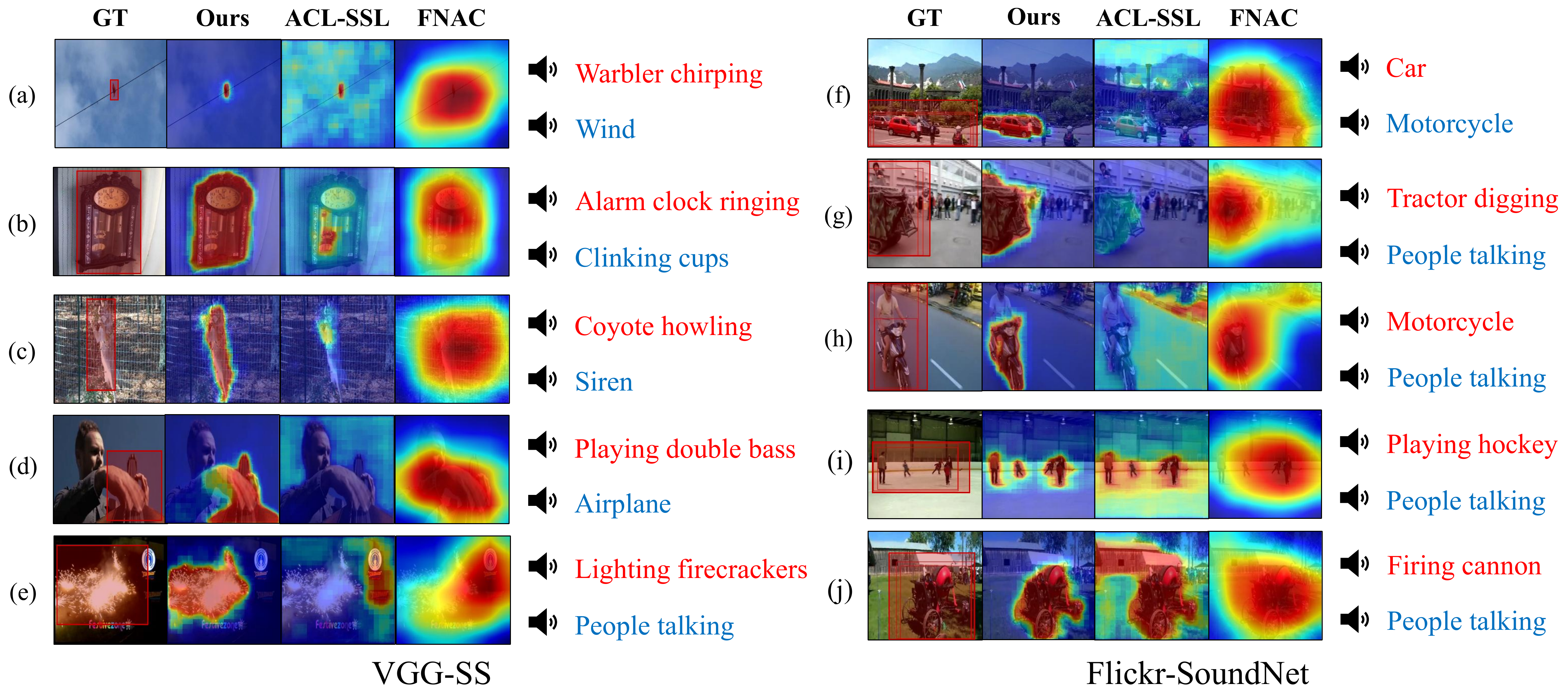}
    \caption{\textbf{Qualitative Comparison under Mixed Audio Conditions.} Localization results on the VGG-SS and Flickr-SoundNet test sets are visualized for scenarios where a single scene contains both sounds associated with the ground-truth source (red text) and sounds unrelated to the source (blue text).}
    \label{fig:qualitative}
    \vspace{-7mm}
\end{figure*}


\begin{table}[t]
    \centering
    \caption{Ablation Results of CFSA Components.} 
    \label{tab:abl_cfsa}
    \resizebox{1.0\linewidth}{!}{
    \begin{tabular}{lccc|cccccc}
    \toprule
    \rowcolor{white} & \multirow{2}{*}{\textit{InfoNCE}} & \multirow{2}{*}{\textit{MSE}} & \multirow{2}{*}{\textit{w}} &  \multicolumn{2}{c}{\textbf{VGG-SS}} & \multicolumn{2}{c}{\textbf{AVS-S4}} & \multicolumn{2}{c}{\textbf{Ext. VGG-SS}} \\ 
    
     & & & & \textbf{cIoU $\uparrow$} & \textbf{AUC $\uparrow$} & \textbf{mIoU $\uparrow$} & \textbf{F-Score $\uparrow$} & \textbf{AP $\uparrow$} & \textbf{max-F1 $\uparrow$} \\ 
     \hline
    (A) & \cmark & & & 55.43 & 49.40 & 64.73 & 73.52 & 45.12 & 55.00 \\
    (B) & \cmark & \cmark & & 55.57 & 49.99 & \textbf{65.31} & \textbf{75.42} & 45.21 & 55.10 \\
    (C) & \cmark & & \cmark & \underline{57.62} & \underline{50.91} & 65.04 & 74.32 & \underline{47.27} & \underline{57.00} \\
    \rowcolor{blue!20}
    (D) & \cmark & \cmark & \cmark & \textbf{57.99} & \textbf{51.20} & \underline{65.08} & \underline{74.48} & \textbf{47.77} & \textbf{57.30} \\
    \rowcolor{lightgray!40}
    \bottomrule
    \end{tabular}}
    \vspace{-5mm}
\end{table}

\subsection{Ablation Study}
\textbf{Effect of VGSP and CFSA.} 
Tab.~\ref{tab:ablation} reports an ablation study evaluating the contribution of each component to audio-visual alignment and localization performance. The study compares (A) a baseline using global audio representations directly, (B) a VGSP variant that emphasizes scene-related audio components using visual cues, and (C) the full model further incorporating CFSA to precisely align components corresponding to the true sound source.

As shown in the table, applying VGSP yields consistent improvements across all metrics, indicating reduced influence of scene-irrelevant components and prioritized incorporation of scene-relevant sounds into alignment. Incorporating CFSA further improves performance, suggesting that components corresponding to the true sound source are aligned more precisely even among scene-relevant components. These results support the view that the two-stage design—selectively refining scene-consistent audio candidates (VGSP) and performing fine-grained source-oriented alignment among the refined components (CFSA)—is a key factor behind the performance gains.

\textbf{Effect of CFSA Components.} 
Tab.~\ref{tab:abl_cfsa} analyzes the contribution of each CFSA
component. Compared with the InfoNCE-only setting (A), adding the MSE term (B) improves performance, indicating that direct supervision on positive audio--visual pairs provides complementary alignment signals that are not fully captured by the contrastive objective alone. Using a learnable temperature without the MSE term (C) also improves performance over (A), showing that adaptively controlling the sharpness of the similarity distribution helps regulate alignment difficulty during training. The full CFSA objective (D), which combines InfoNCE, MSE, and the learnable temperature, achieves the best overall performance, demonstrating that the MSE term and the learnable temperature play complementary roles in supporting fine-grained and coarse-to-fine audio--visual alignment.

\textbf{Effect of the Learnable Temperature in CFSA.} 
This experiment examines whether the learnable temperature parameter in CFSA enables semantically consistent coarse-to-fine alignment without being sensitive to initialization. An ablation is conducted by comparing a fixed-temperature setting with a learnable-temperature setting. As shown in Tab.~\ref{tab:temp_params}, performance varies substantially across the evaluated fixed temperature values, whereas the learnable-temperature setting achieves consistently strong performance across all datasets with minimal sensitivity to initialization. This suggests that CFSA automatically adjusts alignment strength during training, encouraging a gradual transition from loose scene-level alignment to precise source-level alignment, thereby focusing on alignment-relevant audio components and suppressing the influence of irrelevant components.


\begin{figure*}[t]
    \centering
    \includegraphics[width=1.0\linewidth]{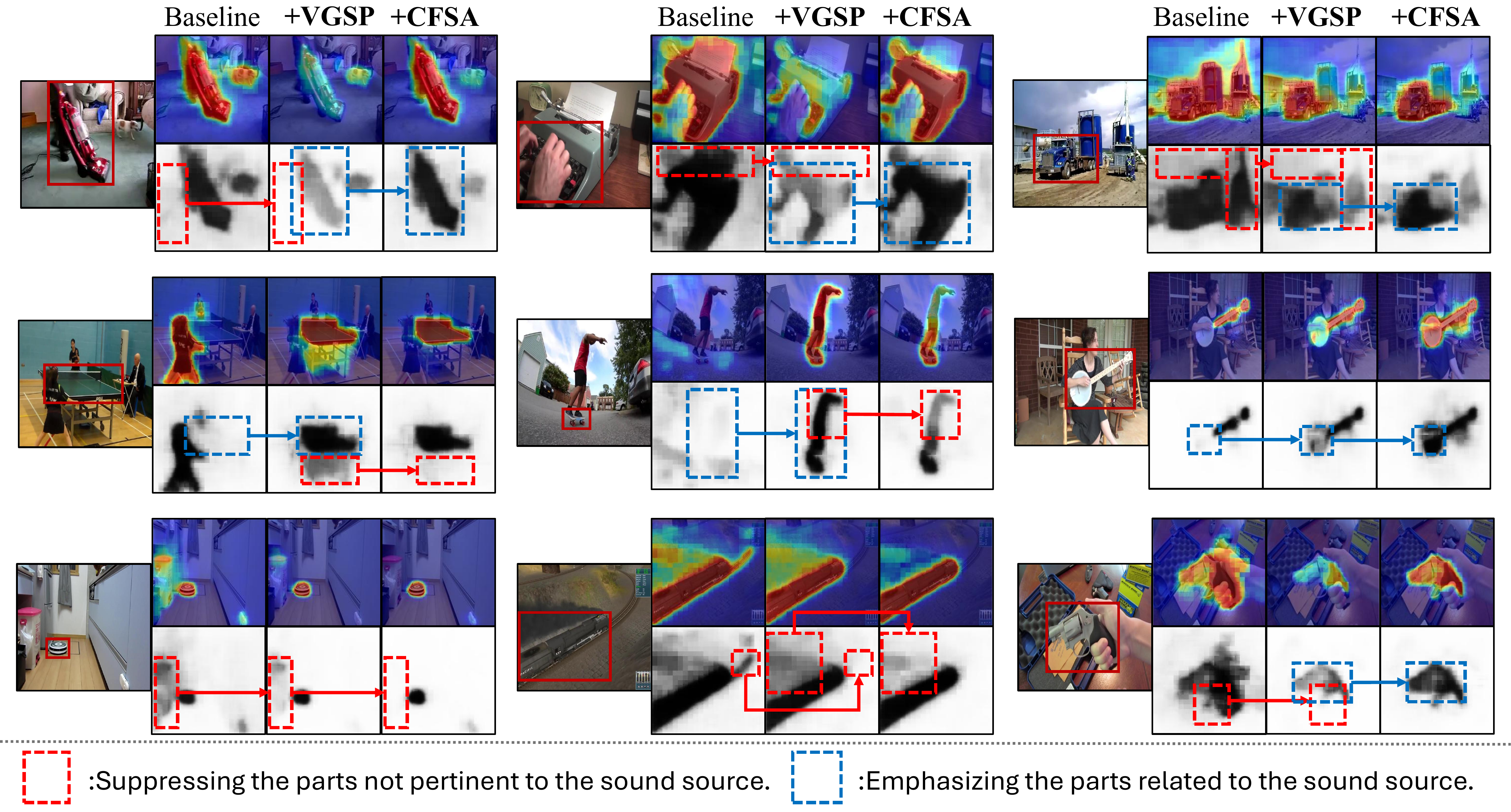}
    \caption{\textbf{Qualitative Effect of Progressive Component Integration.} Localization results on the VGG-SS test set are visualized for the baseline, baseline+VGSP, and baseline+VGSP+CFSA settings. Adding VGSP reduces spurious activations in background regions and concentrates responses around source-related objects, while further incorporating CFSA yields more precise localization of the true sound source.}
    \label{fig:abl_step}
    \vspace{-5mm}
\end{figure*}

\begin{table}[t]
    \centering
    \caption{Ablation Results of Learnable Temperature in CFSA: \\ Learnable($w_{\text{temp}}$) vs. Constant(\(\tau\)).} 
    \label{tab:temp_params}
    \resizebox{1.0\linewidth}{!}{
    \begin{tabular}{lcc|cccccc}
        \toprule 
        \rowcolor{white} & \multirow{2}{*}{\textit{Setting}} & \multirow{2}{*}{\textit{Init Value}} &  \multicolumn{2}{c}{\textbf{VGG-SS}} & \multicolumn{2}{c}{\textbf{AVS-S4}} & \multicolumn{2}{c}{\textbf{Ext. VGG-SS}} \\ 
        & & & \textbf{cIoU $\uparrow$} & \textbf{AUC $\uparrow$} & \textbf{mIoU $\uparrow$} & \textbf{F-Score $\uparrow$} & \textbf{AP $\uparrow$} & \textbf{max-F1 $\uparrow$} \\ 
         \hline
        (A) & Constant & $0.06$ & 29.32 & 34.21 & 34.77 & 40.83 & 27.51 & 35.20 \\
        (B) & Constant & $0.07$ & {55.70} & 49.97 & 64.59 & 73.76 & 45.77 & \underline{55.80} \\
        (C) & Constant & $0.08$ & 55.60 & 49.75 & 64.79 & \textbf{74.63} & 44.71 & 54.40 \\ 
        \hline
        (D) & Learnable & $0.06$ & \underline{57.19} & \underline{50.54} & 64.96 & 74.39 & 46.42 & \underline{55.80} \\
        \rowcolor{blue!20}(E)  & Learnable & $0.07$ & \textbf{57.99} & \textbf{51.20} & \textbf{65.08} & \underline{74.48} & \textbf{47.77} & \textbf{57.30} \\
        (F) & Learnable & $0.08$ & 56.69 & 50.08 & \underline{65.03} & 74.14 & \underline{46.54} & 55.40 \\
        \rowcolor{lightgray!40}
        \hline
    \end{tabular}}
    \vspace{-3mm}
\end{table}

\subsection{Qualitative Results}
\textbf{Comparison under Heterogeneous Audio Conditions.}
Fig.~\ref{fig:qualitative} presents qualitative comparisons in scenarios where source-relevant sounds and source-irrelevant sounds (marked in blue) coexist within the same scene. Under such conditions, existing methods exhibit activations that spread to background regions or irrelevant objects due to interference from source-irrelevant audio components. In contrast, the proposed method produces more concentrated activations on visual regions corresponding to source-relevant sounds while effectively suppressing unnecessary responses induced by irrelevant sounds. This tendency is observed across diverse examples from VGG-SS and Flickr-SoundNet, visually demonstrating that the proposed method localizes sound sources more reliably even when relevant and irrelevant sounds coexist.

\begin{figure}[t]
    \centering
    \includegraphics[width=1.0\linewidth]{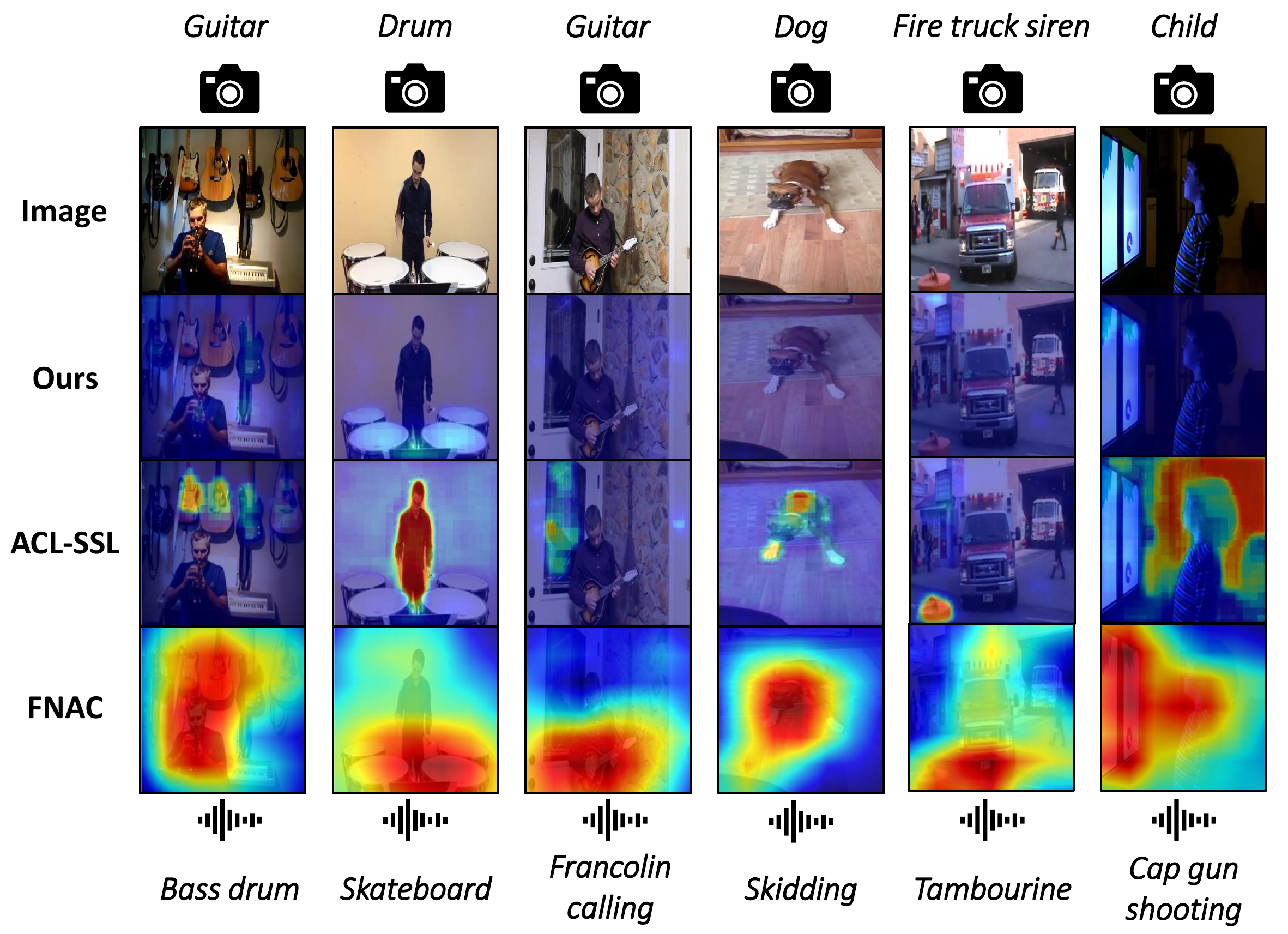}
    \caption{\textbf{Qualitative Results on Audio–Visual Mismatched Pairs.} Localization results on the Extended VGG-SS benchmark for audio–visual mismatched pairs. The proposed method suppresses localization responses under mismatched conditions, while existing methods exhibit spurious activations.}
    \label{fig:interactive}
    \vspace{-7mm}
\end{figure}

\textbf{Effect of Component Integration.}
Fig.~\ref{fig:abl_step} visualizes the localization results on VGG-SS as the proposed components are progressively incorporated into the baseline. As shown, the baseline tends to activate background regions unrelated to the sound source because source-irrelevant components in the global audio representation participate in alignment. Adding VGSP selectively emphasizes audio components semantically related to the scene using visual cues, thereby reducing the influence of irrelevant components and concentrating activation on regions corresponding to the sound source. When CFSA is further applied, alignment between the selected audio components and visual features is progressively refined from the scene level to the source level, making correspondence to the true sound source clearer. These stepwise changes demonstrate that selecting alignment-relevant audio components and gradually narrowing the alignment focus effectively refines visual correspondence to the sound source.

\begin{figure}[!t]
    \centering
    \includegraphics[width=1.0\linewidth]{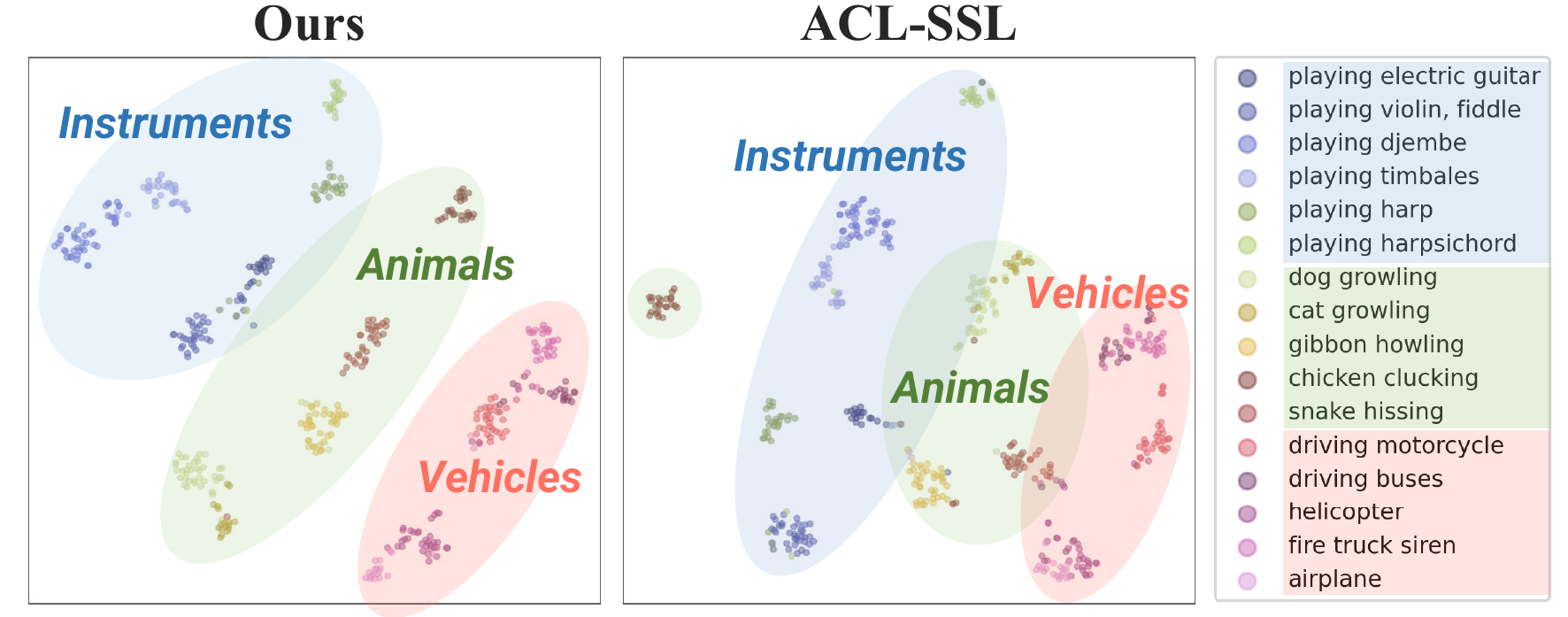}
    \caption{\textbf{t-SNE Visualization of Global Audio Embeddings.} t-SNE visualization of learned audio embeddings for the Instruments, Animals, and Vehicles categories. The proposed method exhibits more structured and coherent embedding distributions compared to the baseline~\cite{ACL}, with clearer inter-category separation and improved intra-category organization.}
    \label{fig:tsne}
    \vspace{-3mm}
\end{figure}

\textbf{Audio–Visual Mismatched Pairs.} 
Fig.~\ref{fig:interactive} shows localization results on Extended VGG-SS when the semantics of audio and image do not match. As illustrated, existing methods tend to produce activations on certain regions even when the input audio is not semantically aligned with any visual object in the image. In contrast, the proposed method suppresses activations in such mismatched cases and refrains from localization when semantically consistent audio–visual correspondence is absent. This result visually supports that the proposed design selectively reflects alignment-relevant audio components and effectively reduces unnecessary activations under audio–visual semantic mismatch.

\textbf{t-SNE Visualization of Global Audio Embeddings.} 
Fig.~\ref{fig:tsne} presents a t-SNE visualization of the learned global audio embedding $\mathbf{A}$ for the Instruments, Animals, and Vehicles categories. In the baseline model, although the three categories are broadly separated, the internal cluster structures are not formed consistently. For example, within Animals, sounds such as \textit{chicken clucking} are located apart from the surrounding cluster, and within Vehicles, visually and acoustically similar categories such as \textit{fire truck siren} and \textit{driving buses}, as well as \textit{airplane} and \textit{helicopter}, tend to be intermingled rather than clearly separated.

In contrast, the proposed method yields clearer cluster boundaries and more coherent intra-class structures, where similar sounds are distributed more compactly. In particular, within Vehicles, \textit{fire truck siren} vs.\ \textit{driving buses}, as well as \textit{airplane} vs.\ \textit{helicopter}, are more distinctly separated than in the baseline, and improved intra-class consistency is also observed in Animals and Instruments. These results qualitatively demonstrate that, by aligning global audio embeddings while emphasizing sound components directly related to the sound source, the proposed method learns more structured and semantically organized representations in the audio embedding space.

\subsection{Additional Analysis and Discussion}
\label{sec:discussion}

\begin{table}[t]
    \centering
    \caption{Effect of input construction on AVSBench-MS3 performance.} 
    \label{tab:avsbench_ms3_analysis}
    \resizebox{1.0\linewidth}{!}{
    \begin{tabular}{lcccccc}
        \toprule
        \cellcolor{white}
        \multirow{2}{*}{\textbf{Method}} &  \multicolumn{2}{c}{\textbf{Interpolation}} & \multicolumn{2}{c}{\textbf{Repeat}} & \multicolumn{2}{c}{\textbf{Zero-Padding}} \\
        & \textbf{mIoU $\uparrow$} & \textbf{F-Score $\uparrow$} & \textbf{mIoU $\uparrow$} & \textbf{F-Score $\uparrow$} & \textbf{mIoU $\uparrow$} & \textbf{F-Score $\uparrow$} \\
        \midrule
        \midrule
        ACL-SSL~\cite{ACL} & 31.08 & 33.22 & 38.96 & 43.39 & 36.30 & 40.15 \\
        \rowcolor{blue!20}\textbf{Ours} & \textbf{40.27} & \textbf{44.81} & \textbf{39.12} & \textbf{43.73} & \textbf{39.12} & \textbf{43.51} \\
        \bottomrule
    \end{tabular}
    }
    \vspace{-5mm}
\end{table}

\textbf{Analysis of Performance Trends Across Settings.} The proposed method yields more pronounced gains in the single-source and semantic-mismatch settings than in the multi-source setting. In single-source scenes, scene-consistent components are more likely to correspond to a single sounding object, allowing VGSP's pre-filtering to more directly amplify target-source-related cues and produce a clearer localization signal. In the semantic-mismatch setting, the similarity-based reweighting in VGSP suppresses rather than enhances scene-consistent components, thereby reducing unnecessary activation. In multi-source scenes, however, multiple scene-consistent sources may persist within the same global audio representation even after pre-filtering, causing the performance benefit to be distributed across several sounding objects and resulting in a relatively smaller gain per source.

\begin{table}[t]
    \centering
    \caption{Robustness under heavy acoustic noise on VGG-SS test.}
    \label{tab:heavy_noise}
    \resizebox{1.0\linewidth}{!}{
    \begin{tabular}{lccccc}
        \toprule
        \textbf{Method (cIoU / AUC)} 
        & \textbf{Clean}
        & \textbf{SNR 10 dB}
        & \textbf{SNR 0 dB}
        & \textbf{SNR $-$5 dB} \\
        \midrule
        \midrule
        ACL-SSL~\cite{ACL} 
        & 49.46 / 46.32
        & 45.74 / 43.43
        & 36.70 / 35.82
        & 27.25 / 27.74 \\
        
        \rowcolor{blue!20}\textbf{Ours}
        & \textbf{57.99 / 51.20}
        & \textbf{58.35 / 51.34}
        & \textbf{58.37 / 51.28}
        & \textbf{57.91 / 51.02} \\
        \bottomrule
    \end{tabular}
    }
    \vspace{-5mm}
\end{table}

\textbf{Analysis of AVSBench Multi-Source Performance.} The proposed method does not outperform SouPLe~\cite{SOUPLE} and ACL-SSL~\cite{ACL} on AVSBench-MS3. We believe this is partially attributable to a dataset-specific input formatting constraint: our method takes a 10-second audio input, whereas AVSBench multi-source provides 5-second stereo audio, requiring concatenation of the two channels to construct the required input length. This may introduce an unnatural temporal discontinuity, to which our method may be more sensitive than the baseline due to VGSP's similarity-based reweighting over the audio representation. To examine this, we conducted a controlled diagnostic analysis using three alternative single-channel-based 10-second input constructions (Interpolation, Repeat, Zero Padding) and compared our method with ACL-SSL~\cite{ACL} under the same conditions, with results summarized in Tab.~\ref{tab:avsbench_ms3_analysis}. Under all three variants, our method outperformed ACL-SSL under the same input construction, and all three results also exceeded our own performance under the original stereo-concatenation input setting. 
These results indicate that the dataset-specific input construction is one contributing factor to the performance gap observed on AVSBench-MS3. However, this diagnostic analysis does not fully rule out the possibility that the current framework has limited robustness under complex multi-source conditions. As discussed above, multiple scene-consistent sources may remain within a single global audio representation, causing the refinement benefit of VGSP to be distributed across multiple sounding sources and thereby yielding relatively smaller gains than in single-source or audio–visual mismatch settings. Further improving robustness under such complex multi-source conditions therefore remains an important direction for future work.

\textbf{Analysis of Robustness under Adverse Acoustic Conditions.} To further evaluate localization robustness, the VGG-SS test audio is perturbed by adding noise or an interfering sound source, while the visual inputs and ground-truth annotations remain unchanged. Signal-to-noise ratio (SNR) and signal-to-interference ratio (SIR) are set to 10, 0, and $-5$ dB for heavy noise and overlapping sources, respectively.
As shown in Tab.~\ref{tab:heavy_noise}, ACL-SSL~\cite{ACL} exhibits increasing degradation under stronger additive noise, with cIoU and AUC dropping by 22.21 and 18.58 from the clean condition at an SNR of $-5$ dB. In contrast, the proposed method maintains nearly unchanged performance across the tested noise levels, with decreases of only 0.08 and 0.18 at $-5$ dB.
As reported in Tab.~\ref{tab:overlapping_source}, the proposed method also exhibits smaller degradation under overlapping-source interference. At an SIR of $-5$ dB, its cIoU and AUC decrease by 7.11 and 5.86 from the clean condition, compared with 29.22 and 23.59 for ACL-SSL. Although performance decreases as the interfering source becomes stronger, the proposed method consistently maintains more reliable localization than the baseline.
Overall, these results support the effectiveness of scene-consistent audio refinement and progressive source-oriented alignment in maintaining stable audio–visual correspondence under adverse acoustic conditions.

\begin{table}[t]
    \centering
    \caption{Robustness under overlapping sound sources on VGG-SS test.}
    \label{tab:overlapping_source}
    \resizebox{1.0\linewidth}{!}{
    \begin{tabular}{lccccc}
        \toprule
        \textbf{Method (cIoU / AUC)} 
        & \textbf{Clean}
        & \textbf{SIR 10 dB}
        & \textbf{SIR 0 dB}
        & \textbf{SIR $-$5 dB} \\
        \midrule
        \midrule
        ACL-SSL~\cite{ACL}
        & 49.46 / 46.32
        & 42.69 / 40.60
        & 29.54 / 29.75
        & 20.24 / 22.73 \\
        
        \rowcolor{blue!20}\textbf{Ours}
        & \textbf{57.99 / 51.20}
        & \textbf{57.83 / 50.96}
        & \textbf{55.21 / 48.64}
        & \textbf{50.88 / 45.34} \\
        \bottomrule
    \end{tabular}
    }
    \vspace{-5mm}
\end{table}

\vspace{-3mm}
\section{Conclusion}
This study addresses a fundamental limitation in audio-visual learning, where global audio embeddings contain source-irrelevant components that hinder fine-grained alignment and stable sound source localization, particularly under background noise, multiple sources, and audio-visual mismatch. 
To address this issue, a design principle is introduced to explicitly control which audio components participate in alignment. Visual-Guided Selective Perception (VGSP) narrows the global audio representation to scene-consistent candidates using visual cues, while Coarse-to-Fine Semantic Alignment (CFSA) progressively refines alignment among these candidates toward components corresponding to the true sound source. Extensive experiments demonstrate substantial performance improvements across most benchmarks and effective suppression of unnecessary activations under heterogeneous acoustic conditions.
Beyond aligning global audio representations as-is, this study demonstrates that the internal composition of audio representations and components contributing to alignment should be structurally designed for reliable audio-visual learning. These design principles may also inform representation learning beyond sound source localization. Potential directions for future work include task-specific adaptations for group activity recognition~\cite{yan2020higcin}, compositional action recognition~\cite{yan2023progressive}, few-shot action recognition~\cite{qu2025mvp,qu2026spatio}, token compression~\cite{xing2026vision}, and dense audio–visual event localization~\cite{xing2025locality}. The proposed approach offers a meaningful direction toward more robust audio-visual alignment and realistic multimodal perception.

\vspace{-3mm}

\section*{Acknowledgments}
\noindent This work was supported by the National Research Foundation of Korea (NRF) grant funded by the Korea government(MSIT)(RS-2024-00456589) and Korea Planning \& Evaluation Institute of Industrial Technology(KEIT) grant funded by the Korea government(MOTIE) (No. RS2024-00442120, Development of AI technology capable of robustly recognizing abnormal and dangerous situations and behaviors during night and bad weather conditions).

\vspace{-3mm}


\newpage

\clearpage

\vfill

\clearpage

\setcounter{figure}{0}
\setcounter{table}{0}
\setcounter{equation}{0}
\setcounter{section}{0}
\setcounter{subsection}{0}

\renewcommand{\thefigure}{S\arabic{figure}}
\renewcommand{\thetable}{S-\Roman{table}}
\renewcommand{\theequation}{S\arabic{equation}}
\renewcommand{\thesection}{S-\Roman{section}}
\renewcommand{\thesubsection}{\thesection.\Alph{subsection}}

\renewcommand{\theHfigure}{S.\arabic{figure}}
\renewcommand{\theHtable}{S.\arabic{table}}
\renewcommand{\theHequation}{S.\arabic{equation}}
\renewcommand{\theHsection}{S.\arabic{section}}
\renewcommand{\theHsubsection}{\theHsection.\arabic{subsection}}

\twocolumn[
\begin{center}
    {\Huge Supplementary Material for\\
    Align What Matters: Selective Source-Oriented\\Audio--Visual Alignment for Sound Source Localization\par}
    \vspace{1.5em}
\end{center}
]

\section{Deterministic Annealing in CFSA: Theory and Evidence for Coarse-to-Fine Alignment}
\label{app:cfsa}
In audio–image contrastive learning, InfoNCE~\cite{InfoNCE} normalizes the similarities between a single anchor (e.g., an audio embedding) and multiple candidates (e.g., image embeddings) using a softmax over the inner products of \(\ell_2\)-normalized embeddings, i.e., cosine similarities. During training, the probability of a positive pair, consisting of a semantically corresponding anchor–candidate pair, is maximized, while the probabilities of negative pairs, corresponding to semantically non-matching candidates, are minimized. This objective encourages the embeddings of positive pairs to move closer and those of negative pairs to move farther apart in the embedding space, thereby progressively establishing semantic correspondence between audio and images in the global embedding space.

\begin{figure}[!t]
    \centering
    \includegraphics[width=1.0\linewidth]{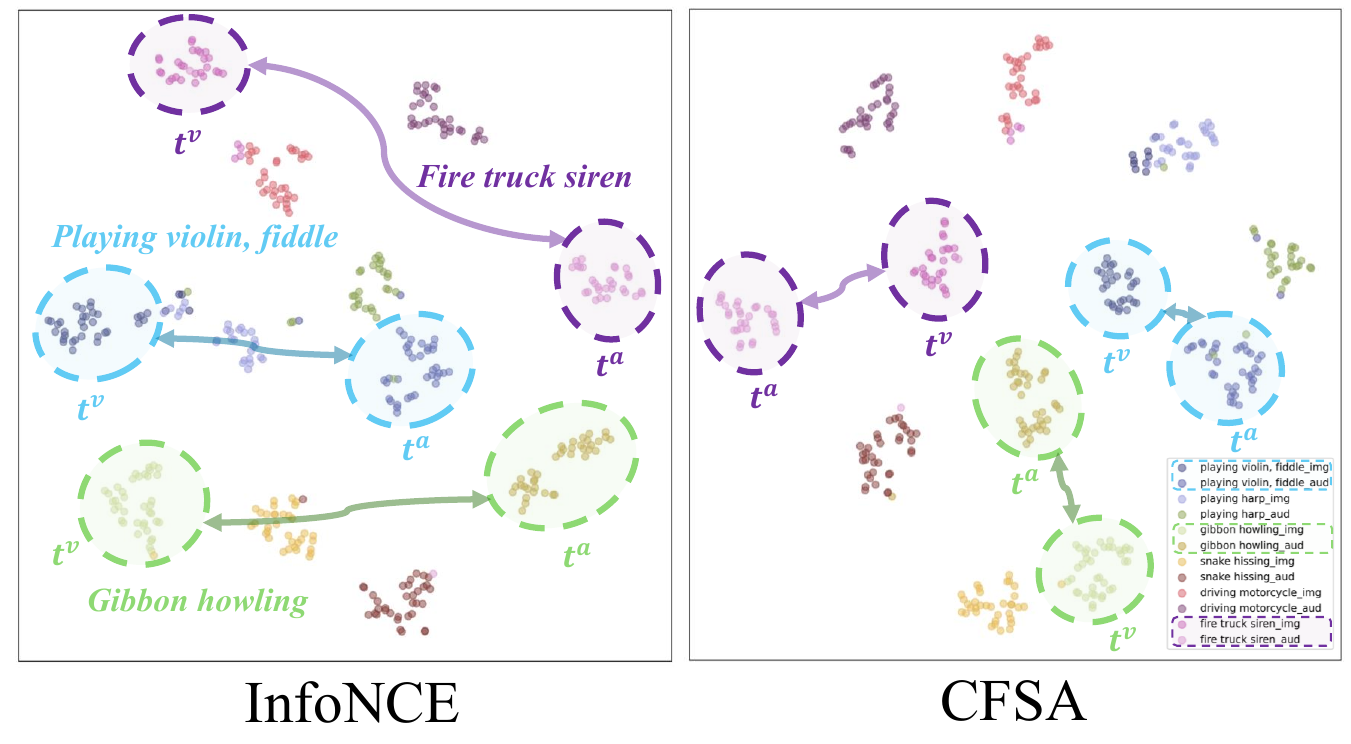}
    \caption{\textbf{t-SNE visualization of audio and image tokens.} t-SNE plots of image tokens ($\boldsymbol{t}^v$) and audio tokens ($\boldsymbol{t}^a$) learned with InfoNCE (left) and CFSA (right). Compared to InfoNCE, CFSA produces more compact class-wise clusters and clearer separation between audio–image token pairs, indicating enhanced fine-grained alignment.}
    \label{fig:obs_tsne}
    \vspace{-5mm}
\end{figure}

As training progresses, positive similarities increase for most samples, while negative similarities decrease. Consequently, the softmax outputs approach a nearly one-hot distribution, leading to a saturation phenomenon. This saturation causes changes in the loss and the gradient magnitudes to become extremely small, resulting in gradient saturation, which impedes further meaningful learning or significantly slows down optimization. Importantly, such a reduction in gradient magnitude does not necessarily imply that audio–visual alignment has been fully achieved. Due to softmax saturation in InfoNCE, the learning signal required to further separate ambiguous samples (i.e., hard negatives) can become insufficient, even when fine-grained semantic alignment remains incomplete. In this case, the representation space may converge to a state characterized by coarse cluster structures, while fine-grained class boundaries remain under-refined. Consistent with this interpretation, the t-SNE visualization in Fig.~\ref{fig:obs_tsne} qualitatively shows that representations learned using InfoNCE alone form partial clusters while still exhibiting ambiguous inter-class boundaries. This suggests that gradient saturation does not necessarily imply complete audio–visual alignment, but can correspond to a state in which further refinement beyond coarse-level alignment becomes difficult.

\begin{figure}[!t]
    \centering
    \includegraphics[width=1.0\linewidth]{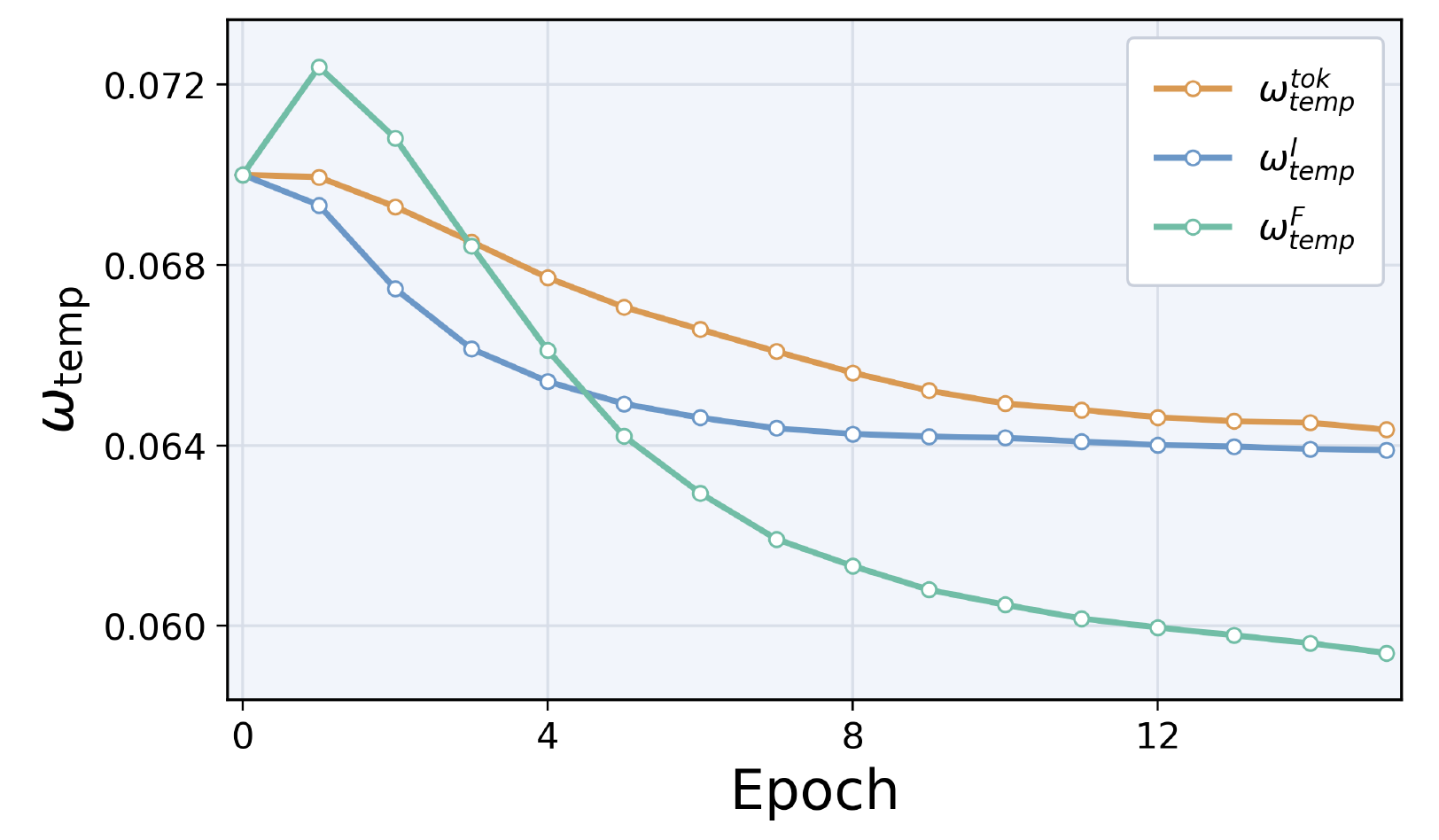}
    \caption{\textbf{Temperature parameter evolution during training.} The figure shows the trajectories of the learnable temperature parameters for the token-level loss ($w_{temp}^{tok}$, $\mathcal{L}_{tok}$), image-level CFSA loss ($w_{temp}^{I}$, $\mathcal{L}_{I}^{\mathrm{CFSA}}$), and feature-level CFSA loss ($w_{temp}^{F}$, $\mathcal{L}_{F}^{\mathrm{CFSA}}$). The temperature parameters exhibit an overall decreasing trend over training epochs, reflecting a progressive transition from coarse to fine alignment.}
    \label{fig:temp_trajectory}
    \vspace{-5mm}
\end{figure}

To alleviate these limitations, Coarse-to-Fine Semantic Alignment (CFSA) jointly employs the InfoNCE loss and a mean squared error (MSE) loss, with both losses sharing a learnable temperature parameter. For simplicity, this section analyzes a generic CFSA objective with a learnable temperature $w$. In CFSA, the MSE loss provides additional gradient signals even when InfoNCE gradients diminish due to softmax saturation, thereby allowing further refinement of the alignment. Specifically, the MSE loss supplies corrective signals for fine-grained similarity differences that are no longer sufficiently reflected by InfoNCE alone, encouraging alignment to continue progressing beyond the coarse stage.

CFSA further regulates training difficulty through the learnable temperature parameter. During the early stages of training, the temperature remains relatively high, resulting in a smoother similarity distribution in which multiple candidates contribute to learning, thereby stabilizing the formation of coarse cluster structures in the embedding space. As training proceeds, the temperature gradually decreases, sharpening the similarity distribution and increasing the contribution of less-aligned candidates, i.e., hard negatives. Through this process, the representation space can be progressively refined from a coarse structure toward a more fine-grained cluster configuration, with clearer inter-class boundaries. This deterministic annealing~\cite{DA} behavior, combined with the additional gradient signals provided by the MSE loss, jointly prevents premature stagnation and enables a smooth transition from coarse to fine alignment.

For this learning behavior to hold, the shared temperature parameter must be updated in a decreasing direction during training. To demonstrate this property, the derivatives of the symmetric InfoNCE loss and the MSE loss with respect to the temperature parameter $w>0$ are analyzed. Let the batch size be $B$, and let the similarity matrix be $\mathbf{S}\in\mathbb{R}^{B\times B}$. The symmetric InfoNCE loss is defined as

\begin{equation}
\resizebox{0.85\columnwidth}{!}{$
\begin{aligned}
   \mathcal{L}_{\text{InfoNCE}} = - \frac{1}{2B}\sum^B_{i=1}\bigr[\text{log}\frac{e^{S_{ii}/w}}{\sum^B_{j=1}e^{S_{ij}/w}}+\text{log}\frac{e^{S_{ii}/w}}{\sum^B_{j=1}e^{S_{ji}/w}}\bigr]
\end{aligned}
$}
\label{eq:obs_info}
\end{equation}
The row-wise and column-wise softmax distributions are given by

\begin{equation}
\resizebox{0.85\columnwidth}{!}{$
\begin{aligned}
   p^{\text{row}}_i(j;w) = \frac{e^{S{ij}/w}}{\sum_t e^{S_{it}/w}},\quad p^{\text{col}}_i(k;w) = \frac{e^{S_{ki}/w}}{\sum_t e^{S_{ti}/w}}
\end{aligned}
$}
\label{eq:obs_info_softmax}
\end{equation}
Based on these distributions, the separation between the positive similarity $S_{ii}$ and the softmax-weighted average of surrounding negative similarities is quantified as

\begin{equation}
\resizebox{0.9\columnwidth}{!}{$
\begin{aligned}
   \Delta^{\text{row}}_{i}(w) := S_{ii} - \sum^B_{j=1}p^{\text{row}}_i(j;w)S_{ij}&,\quad \Delta^{\text{col}}_{i}(w) := S_{ii}-\sum^B_{k=1} p^{\text{col}}_{i}(k;w)S_{ki} \\ 
\end{aligned}
$}
\label{eq:obs_info_deriv}
\end{equation}
The symmetric separation term is defined as

\begin{equation}
\resizebox{0.6\columnwidth}{!}{$
\begin{aligned}
   \Delta_{\text{sym}} := \frac{1}{2B}\sum^B_{i=1} &(\Delta^{\text{row}}_{i}(w) + \Delta^{\text{col}}_{i}(w))
\end{aligned}
$}
\label{eq:obs_info_deriv_all}
\end{equation}
Using these definitions, the derivative of the symmetric InfoNCE loss with respect to the temperature parameter is given by $\frac{\partial\mathcal{L}_{\text{InfoNCE}}}{\partial w}=\frac{\Delta_{\text{sym}}(w)}{w^2}$. The MSE loss is defined as 

\begin{equation}
\resizebox{0.7\columnwidth}{!}{$
\begin{aligned}
   \mathcal{L}_{\text{MSE}}(w)=\frac{1}{B}\sum^B_{i=1}\frac{||\boldsymbol{r}_i||^2}{w^2}, \quad \boldsymbol{r}_i=\boldsymbol{v}^e_i-\mathbf{A}^e_i
\end{aligned}
$}
\label{eq:obs_mse}
\end{equation}
where $R:= \frac{1}{B}\sum^B_{i=1}||\boldsymbol{r}_i||^2$ in Eq.(~\ref{eq:obs_mse}). The derivative of the MSE loss with respect to $w$ is then
$\frac{\partial\mathcal{L}_{\text{MSE}}}{\partial w}= -\frac{2R}{w^3}$. The total loss $\mathcal{L}(w)=\mathcal{L}_{\text{InfoNCE}}(w)+\mathcal{L}_{\text{MSE}}(w)$ has the derivative 

\begin{equation}
\resizebox{0.35\columnwidth}{!}{$
\begin{aligned}
   \frac{\partial \mathcal{L}}{\partial w}=\frac{\Delta_{\text{sym}}(w)}{w^2}-\frac{2R}{w^3}
\end{aligned}
$}
\label{eq:obs_all_deriv}
\end{equation}

The equilibrium point between the two opposing effects satisfies $w^*\Delta_{\text{sym}}(w^*) = 2R$. As training progresses, intra-class compactness improves and inter-class separation increases, causing $\Delta_{\text{sym}}(w)$ to increase while the mean squared discrepancy $R$ decreases. This leads to $w^* = \frac{2R}{\Delta_{\text{sym}}(w^*)}$, suggesting that the training dynamics favor a lower temperature as alignment progresses. In particular, in the convergence regime where $R \rightarrow 0$, the following holds for any finite $w>0$: $\frac{\partial \mathcal{L}}{\partial w}=\frac{\Delta_{\text{sym}}(w)}{w^2}>0$, which causes gradient descent to favor a reduction in $w$.

This overall decreasing trend is observed in practice, as illustrated by the temperature trajectories shown in Fig.~\ref{fig:temp_trajectory}. Correspondingly, the refinement of the embedding space from a coarse structure to a fine-grained structure is evident in the t-SNE visualization in Fig.~\ref{fig:obs_tsne}. When only InfoNCE is used, the representation space remains at a coarse level with ambiguous inter-cluster boundaries. In contrast, applying CFSA leads to more compact aggregation of samples belonging to the same class and progressively clearer separation between neighboring classes.

Taken together, the analytically derived temperature dynamics, the empirically observed temperature trajectories, and the resulting evolution of the embedding structure collectively support CFSA as a theoretically motivated and empirically supported coarse-to-fine alignment mechanism, rather than a heuristic design choice.

\section{Additional Experiments and Analyses}

\subsection{Ablation Study on CFSA across Different Alignment Levels}

\begin{table}[h]
    \centering
    \caption{Ablation Results of CFSA placement across alignment losses.} 
    \label{tab:abl_cfsa_loss}
    \resizebox{1.0\linewidth}{!}{
    \begin{tabular}{lccc|cccccc}
    \toprule
    \rowcolor{white} & \multirow{2}{*}{$\mathcal{L}_{I}$} & \multirow{2}{*}{$\mathcal{L}_F$} & \multirow{2}{*}{$\mathcal{L}_{tok}$} &  \multicolumn{2}{c}{\textbf{VGG-SS}} & \multicolumn{2}{c}{\textbf{AVS-S4}} & \multicolumn{2}{c}{\textbf{Ext. VGG-SS}} \\ 
     & & & & \textbf{cIoU $\uparrow$} & \textbf{AUC $\uparrow$} & \textbf{mIoU $\uparrow$} & \textbf{F-Score $\uparrow$} & \textbf{AP $\uparrow$} & \textbf{max-F1 $\uparrow$} \\ 
     \hline
    (A) & & & & 55.43 & 49.40 & 64.73 & 73.52 & 45.12 & 55.00 \\
    (B) & \cmark & & & 57.25 & 50.47 & 63.77 & 72.93 & 46.04 & 56.30 \\
    (C) & & \cmark & & 55.51 & 49.73 & 64.11 & 73.35 & 45.12 & 55.10 \\
    (D) & & & \cmark & 55.87 & 49.96 & 62.76 & 72.08 & 45.55 & 54.80 \\
    (E) & \cmark & \cmark & & 56.73 & 50.18 & 63.91 & 73.38 & 45.35 & 55.70 \\
    (F) & \cmark & & \cmark & 56.38 & 50.14 & 62.82 & 72.59 & 45.15 & 55.20 \\
    (G) & & \cmark & \cmark & \underline{57.76} & \underline{50.70} & \textbf{66.98} & \textbf{75.72} & \underline{47.61} & \underline{56.60}  \\
    \rowcolor{blue!20}
    (H) & \cmark & \cmark & \cmark & \textbf{57.99} & \textbf{51.20} & \underline{65.08} & \underline{74.48} & \textbf{47.77} & \textbf{57.30} \\
    \rowcolor{lightgray!40}
    \bottomrule
    \end{tabular}}
\end{table}

This experiment analyzes whether Coarse-to-Fine Semantic Alignment (CFSA) exhibits consistent effectiveness across different audio–visual alignment objectives. Specifically, CFSA is applied to some or all of the token-level, feature-level, and image-level alignment losses to examine whether the effectiveness of CFSA depends on the alignment level or operates as a general coarse-to-fine mechanism regardless of alignment location. The performance of each configuration is reported in Tab.~\ref{tab:abl_cfsa_loss}.

The baseline configuration (A), in which CFSA is not applied, generally exhibits relatively low performance across the evaluated settings. In contrast, applying CFSA to a single alignment stage (B–D) generally improves performance over the baseline. This observation indicates that CFSA is not restricted to a specific embedding level or alignment formulation, but instead functions as a mechanism that regulates the alignment process itself in a coarse-to-fine manner.

When CFSA is applied to two alignment stages simultaneously (E–G), competitive or improved performance is observed compared to single-stage application, and applying CFSA to all alignment stages (H) achieves the best performance on most evaluation metrics. These results demonstrate that CFSA consistently induces coarse-to-fine transitions across different levels of audio–visual alignment, and that its effect can be cumulatively strengthened as it is applied to multiple alignment stages.

Overall, these ablation results quantitatively support that CFSA is not a technique specialized for a particular alignment level, but rather a general alignment mechanism that can provide performance improvements across token-, feature-, and image-level alignments through a shared coarse-to-fine alignment principle.

\subsection{Ablation Study on VGSP Weighting Strategy}

\begin{table}[h]
    \centering
    \caption{Ablation Results on weighting of scene-relevant audio components in VGSP} 
    \label{tab:abl_vgsp_weight}
    \resizebox{1.0\linewidth}{!}{
    \begin{tabular}{lcc|cccccc}
    \toprule
    \rowcolor{white} & \multirow{2}{*}{\textit{$\alpha$}} & \multirow{2}{*}{\textit{$\beta$}} &  \multicolumn{2}{c}{\textbf{VGG-SS}} & \multicolumn{2}{c}{\textbf{AVS-S4}} & \multicolumn{2}{c}{\textbf{Ext. VGG-SS}} \\ 
     & & & \textbf{cIoU $\uparrow$} & \textbf{AUC $\uparrow$} & \textbf{mIoU $\uparrow$} & \textbf{F-Score $\uparrow$} & \textbf{AP $\uparrow$} & \textbf{max-F1 $\uparrow$} \\ 
     \hline
    (A) & 0.5 & 0.5 & 48.81 & 44.48 & 57.36 & 65.20 & 43.79 & 51.70 \\
    \rowcolor{blue!20} (B) & 0.7 & 0.3 & \textbf{57.04} & \textbf{50.35} & \underline{64.61} & \underline{73.42} & \underline{46.23} & \textbf{56.10} \\
    (C) & 0.9 & 0.1 & 56.05 & 49.95 & 63.66 & 73.36 & 46.12 & 55.30 \\
    (D) & 1.0 & 0.0 & \underline{56.56} & \underline{50.16} & \textbf{65.06} & \textbf{74.09} & \textbf{46.58} & \underline{56.00} \\
    \rowcolor{lightgray!40}
    \bottomrule
    \end{tabular}}
\end{table}

This experiment analyzes the impact of emphasizing scene-relevant audio components in VGSP on sound source localization performance. To this end, a simple variant is evaluated in which scene-relevant and scene-irrelevant components are linearly combined using fixed weights, instead of the similarity-based weighting strategy proposed in the main paper. Performance variations under different weighting configurations are compared, and the results are summarized in Tab.~\ref{tab:abl_vgsp_weight}.

The results show that combining scene-relevant and scene-irrelevant components with equal weights yields the lowest overall performance, while assigning higher weights to scene-relevant components generally improves performance over the equal-weight setting. Notably, even the configuration that uses only the scene-aligned component achieves stable performance gains, suggesting that audio–visual alignment and localization become more effective when the audio embedding is primarily composed of components that are semantically related to the scene.

These findings quantitatively support the design motivation of VGSP, namely that suppressing scene-inconsistent components and increasing the contribution of scene-consistent candidates can provide a more favorable audio representation for downstream alignment and localization. They do not imply that all scene-consistent components are directly localization-relevant; rather, they support the use of scene-consistent emphasis as a candidate-refinement step before source-level disambiguation. However, fixed-weight combinations apply the same weighting scheme to all samples and are thus limited in capturing sample-wise variations in audio–visual correspondence. For this reason, the main paper adopts a similarity-based weighting strategy that continuously adjusts the contribution of scene-relevant components according to sample-specific audio–visual similarity, enabling more flexible and adaptive control.

\subsection{Stability Analysis of VGSP Reweighting During Training.}

Since the VGSP reweighting is applied exclusively to semantically matched positive audio–image pairs during training, correct emphasis requires $S^t > 0$ to hold for these pairs. To verify this, we analyzed the proportion of positive training samples yielding $S^t < 0$ across epochs. In the first epoch, only 0.026\% of samples yield $S^t < 0$, and this drops to 0\% in all subsequent epochs. These results support the observation that the token-level alignment enforced by $\mathcal{L}_{tok}$ effectively guides $S^t$ toward semantically meaningful audio–visual correspondence, and that the risk of emphasizing scene-relevant audio components in an incorrect direction is negligible in practice.

\begin{table}[h]
    \centering
    \caption{Computational overhead of the proposed method.}
    \label{tab:overhead}
    \renewcommand{\arraystretch}{1.12}
    \setlength{\tabcolsep}{5pt}
    \resizebox{\linewidth}{!}{
    \begin{tabular}{lcccc}
        \toprule
        \rowcolor{white}
        \cellcolor{white}\makecell[l]{\textbf{Method}}
        & \makecell[c]{\textbf{Inference FLOPs} $\downarrow$\\\textbf{(GFLOPs/sample)}}
        & \makecell[c]{\textbf{Inference Latency} $\downarrow$\\\textbf{(ms/sample)}}
        & \makecell[c]{\textbf{Model Size} $\downarrow$\\\textbf{(MB)}}
        & \makecell[c]{\textbf{Training Time / Epoch} $\downarrow$\\\textbf{(min)}}
        \\
        \midrule
        Baseline       & 194.07 & 37.66 & 947.34  & 66.9 \\
         +VGSP          & 280.58 & 47.65 & 1033.65 & 73.7 \\
        +VGSP +CFSA & 280.58 & 47.65 & 1033.65 & 74.0 \\
        \bottomrule
    \end{tabular}%
    }
    \vspace{-2mm}
\end{table}

\subsection{Computational overhead}

Tab.~\ref{tab:overhead} summarizes the inference FLOPs, inference latency, model size, and training time per epoch of the baseline and the proposed method, measured on an RTX 3090 GPU under the same input configuration described in Sec. VI-A. Compared to the baseline, the full model (+VGSP+CFSA) increases inference FLOPs from 194.07 to 280.58~GFLOPs/sample $(+44.6\%)$, inference latency from 37.66 to 47.65~ms/sample $(+26.5\%)$, model size from 947.34 to 1033.65~MB $(+9.1\%)$, and training time per epoch from 66.9 to 74.0~minutes $(+10.6\%)$. The majority of this overhead is attributable to VGSP, which introduces token-level projection and reweighting modules directly into the inference path. By contrast, CFSA operates solely as a training-time alignment objective and introduces only level-specific scalar learnable temperature parameters, resulting in no measurable change in inference FLOPs, latency, or model size. Overall, the proposed method achieves improved localization performance at the cost of a moderate and quantifiable increase in computation, which represents a reasonable trade-off given the substantial performance gains demonstrated across most benchmarks.

\begin{figure*}[b]
    \centering
    \includegraphics[width=\linewidth,height=0.95\textheight,keepaspectratio]{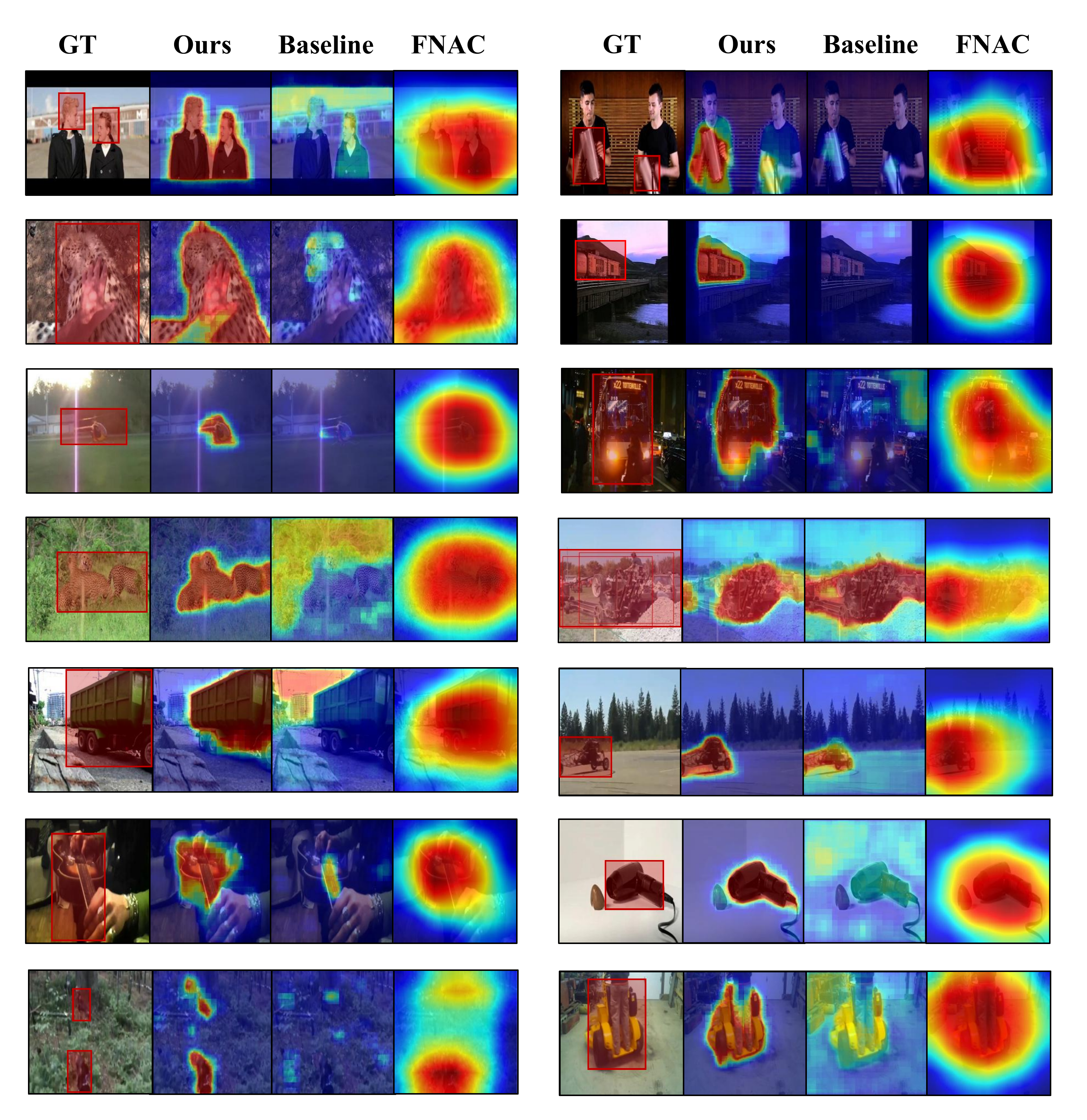}
    \caption{\textbf{Additional qualitative comparisons for sound source localization.}}
    \label{fig:more_qual_res}
    \vspace{-5mm}
\end{figure*}

\section{Additional Qualitative Results}

In this section, additional qualitative results on diverse scenes are presented in Fig.~\ref{fig:more_qual_res}. For each example, comparisons are provided among the ground truth (GT), the proposed method (Ours), the baseline (ACL-SSL~\cite{ACL}), and FNAC~\cite{FNAC}. The proposed method consistently produces activations that are concentrated on object regions associated with the sound source, exhibiting high spatial consistency with the GT bounding boxes. In particular, activation patterns frequently follow the object shape or remain locally concentrated within the object interior.

In contrast, ACL-SSL~\cite{ACL} and FNAC~\cite{FNAC} often generate activations that extend beyond object boundaries or are broadly distributed across the entire scene or around central regions. In some cases, strong responses are observed in background areas that are not directly related to the sound source. Furthermore, while the proposed method maintains stable localization results across diverse acoustic conditions, the compared methods tend to produce more diffuse activation maps with reduced spatial consistency. These qualitative results visually demonstrate that the proposed method achieves more robust and precise sound source localization across a wide range of scenes and acoustic conditions.

\end{document}